\documentclass{article}

\usepackage{microtype}
\usepackage{graphicx}
\usepackage{subcaption}
\usepackage{booktabs}
\usepackage{tikz}
\usetikzlibrary{positioning,fit,calc,arrows.meta,plotmarks}
\definecolor{sfteal}{HTML}{0F6E56}
\pgfdeclarelayer{background}
\pgfsetlayers{background,main}
\usepackage{hyperref}

\usepackage{pgfplots}
\usepackage{pgfplotstable}
\usepgfplotslibrary{groupplots}
\pgfplotsset{compat=1.18}

\usepackage[preprint]{icml2026}

\usepackage{amsmath}
\usepackage{amssymb}
\usepackage{mathtools}
\usepackage{amsthm}

\usepackage{algorithm}
\usepackage{algpseudocode}

\usepackage[capitalize,noabbrev]{cleveref}   

\theoremstyle{plain}

\theoremstyle{definition}

\theoremstyle{remark}

\usepackage[textsize=tiny]{todonotes}

\icmltitlerunning{SpeedForce: Hardware-Aligned Message Passing for Neural Network Interatomic Potentials   }

\begin{document}

\twocolumn[
  \icmltitle{SpeedForce: Hardware-Aligned Message Passing\\
             for Neural Network Interatomic Potentials}

  \icmlsetsymbol{equal}{*}

  \begin{icmlauthorlist}
    \icmlauthor{Matthew Raffel}{OSU}
    \icmlauthor{Alex Mote}{OSU}
    \icmlauthor{Aaron Goyal}{OSU}
    \icmlauthor{Lizhong Chen}{OSU}
  \end{icmlauthorlist}

  \icmlaffiliation{OSU}{School of Electrical Engineering and Computer Science,
    Oregon State University, Corvallis, OR, United States}

  \icmlcorrespondingauthor{Lizhong Chen}{chenliz@oregonstate.edu}

  \icmlkeywords{Machine Learning, Interatomic Potentials, Equivariance,
    GPU Kernels, Molecular Dynamics}

  \vskip 0.3in
]

\printAffiliationsAndNotice{}
\begin{abstract}
We introduce \textit{SpeedForce}, a highly efficient neural network interatomic potential (NNIP) for molecular dynamics that is up to $72.7\times$ faster at calculating energies and atomic forces than leading NNIPs, with comparable or better accuracy. Molecular dynamics is widely used in chemistry, materials science, and biophysics. Its repeated evaluation of energies and forces makes per-evaluation cost critical. In NNIPs, this cost is dominated by message passing, which often generates large intermediate per-edge tensors. Writing and rereading these tensors in global memory for aggregation can create a major memory bottleneck.
SpeedForce addresses this bottleneck by reducing global memory traffic during message passing and differentiation. Its message-passing block performs dense feature projections once per atom, requiring only simple pairwise operations per message. Messages can then be accumulated directly in on-chip registers, avoiding intermediate message storage in global memory. 
On a single NVIDIA H100 GPU, SpeedForce achieves up to two orders of magnitude speedup and is able to handle a 412,776-atom system, $8.8\times$ the largest system supported by any baseline. With only 0.94M parameters, it matches or outperforms the best baselines in energy and force prediction across the evaluated Defective Bilayer Graphene, Formate Decomposition, and Zeolite datasets. Together, these improvements enable molecular dynamics simulations at previously impractical system sizes and timescales.

\end{abstract}

\section{Introduction}
\label{sec:introduction}

Molecular dynamics (MD) simulations are widely used in chemistry, materials science, biophysics, and many other fields to study the movements and interactions of atoms during processes such as chemical reactions and protein folding. An interatomic potential assigns an energy to each atomic configuration, and the forces derived from this energy govern atomic motion. These simulations rely on evaluating interatomic potentials over millions of consecutive numerical integration steps, which is computationally prohibitive with traditional methods. Neural network interatomic potentials (NNIPs) have emerged to bridge this gap, attempting to predict potential energy surfaces at linear computational cost \cite{behler2007generalized, behler2016perspective, schutt2017schnet, von2020exploring, unke2021machine}. However, in practice, computation time per step and available memory limit the system sizes and timescales researchers can simulate. For example, as we show later, GrACE \cite{GrACE}, a leading NNIP, can only evaluate a 47,040-atom zeolite system on a single 80~GB NVIDIA H100 before running out of memory at the next tested system size.

These constraints can affect the physical conclusions drawn from a simulation. Short trajectories can leave differences in the relative stability of molecular configurations unresolved \cite{gonnheimer2026molecular}, while small systems can miss spatial patterns that emerge at larger scales \cite{xie2026incongruent}. Investigating these size effects can itself be restricted by GPU memory \cite{hu2025global}. Reducing evaluation time and memory use therefore makes longer trajectories, additional independent runs, and larger atomic systems more accessible within a fixed computational budget.

To scale to large systems, modern NNIPs represent molecular configurations as spatial graphs, where atoms form nodes and interatomic interactions within a radial cutoff define edges \cite{batzner2022nequip}. Each atom maintains a learned feature representation. During message passing, neighboring atoms contribute messages computed from their features and relative geometry. The receiving atom aggregates these messages to update its representation of the local environment. Message-passing neural networks are well suited to this domain because they naturally accommodate variable system sizes, preserve permutation symmetry among atoms of the same element, and scale linearly when the number of neighbors per atom remains bounded  \cite{gilmer2017neural,batzner2022nequip}.  However, a graph representation alone does not ensure that energy and force predictions respect physical symmetries. For instance, rotating, reflecting, or translating an atomic structure must leave its predicted potential energy unchanged.  Additionally, the predicted forces must rotate and reflect with the structure, a property called $\mathrm{O}(3)$ equivariance, while remaining unchanged under translation \cite{schutt2017schnet,batzner2022nequip}.  To preserve this equivariance, graph neural networks can encode directional information using spherical harmonics \cite{batzner2022nequip, batatia2022mace}, scalar and vector features \cite{schutt2021painn, tholke2022torchmd}, or local coordinate frames \cite{du2023new, du2021se, alphanet}. 

While these equivariant formulations achieve high predictive accuracy, computation and the cost of transferring intermediate data can slow both training and inference \cite{dao2022flashattention, pmlr-v267-lee25l, flashkat}. For a message-passing configuration of $N$ atoms interacting with an average of $\bar{n}$ neighbors per atom, the radius graph contains $E = \bar{n}N$ directed edges. When edge messages and atomic states have comparable feature widths, storing intermediate messages for all edges requires approximately $\bar{n}$ times as much memory as storing the atomic states. In large-system simulations or large-batch training, these intermediate tensors can exhaust available device memory, forcing researchers to reduce system sizes, model sizes, or batch sizes.

Furthermore, even when a model fits in GPU memory, writing edge representations to global memory and reading them back for neighborhood aggregation can saturate memory bandwidth, leaving GPU compute units underutilized as they wait for data. FlashAttention \cite{dao2022flashattention} addresses a similar bottleneck through kernel fusion, combining successive operations within a single GPU program so intermediate values can remain in fast on-chip storage. For message passing, the same principle allows each edge message to be computed and immediately accumulated in registers, avoiding intermediate storage in off-chip global memory. However, applying this approach to NNIPs introduces additional complexity. Messages must account for 3D geometry and smooth distance cutoffs while preserving equivariance. Additionally, computing forces requires differentiating the predicted energy with respect to atomic positions, while training on these forces requires differentiating again. Fusing the final aggregation alone can leave large intermediate tensors generated during earlier stages of message construction. Addressing the memory bottleneck therefore requires limiting intermediate storage throughout message construction, aggregation, and differentiation.

To address the memory footprint and bandwidth limits, we introduce \textit{SpeedForce}, an NNIP designed for GPU execution. Its novel SpeedForce Message Passing (\textit{SFMP}) block weights contributions from neighboring vector states and interatomic directions using invariant query-key interactions modulated by continuous radial gates. Within each SFMP block, dense feature projections operate on atomic states, while the per-edge computation consists of simple dot products, scalar gates, and channelwise scalings. This decoupled formulation preserves equivariance while letting each message be computed and immediately accumulated in on-chip registers. We implement custom fused forward, backward, and second-order backward kernels in Triton \cite{tillet2019triton}, keeping intermediate activations in on-chip registers and recomputing them during backpropagation.

Across Defective Bilayer Graphene, Formate Decomposition, and Zeolite, SpeedForce achieves energy and force prediction accuracy comparable to or better than that of leading NNIPs, using only 0.94M parameters \cite{yang2024mattersimdeeplearningatomistic, batzner2022nequip, alphanet}. In periodic zeolite benchmarks on a single NVIDIA H100 GPU, SpeedForce achieves the lowest energy-and-force inference latency at every system size, with speedups of up to $72.7\times$ and peak throughput $9.0\times$ that of the next closest baseline. In terms of memory consumption, SpeedForce evaluates 412,776 atoms in approximately 402~ms, handling $8.8\times$ as many atoms as the largest baseline run.  To isolate the contribution of kernel fusion to these gains, we benchmark message passing separately on an NVIDIA RTX 5090. At 1,024 atoms, fusion reduces SpeedForce's forward and first-order backward peak allocated memory by factors of $117.7$ and $69.2$, respectively, while increasing throughput by $38.7\times$ and $13.1\times$ relative to its unfused implementation. Together, these improvements expand the system sizes and timescales accessible to molecular dynamics, making previously impractical studies feasible within a fixed memory and computational budget.

The main contributions of this paper are:
\begin{enumerate}
    \item We analyze the memory footprint and traffic of intermediate edge tensors in directional message passing, highlighting their role in limiting system size and computational throughput.
    \item We propose SpeedForce, an NNIP whose message-passing block performs dense feature projections once per atom, requiring only simple pairwise operations that compute and immediately aggregate messages in on-chip registers.
    \item We derive and implement fused forward, backward, and second-order backward GPU kernels in Triton that compute and recompute message intermediates within the neighborhood traversal, eliminating off-chip intermediate edge allocations during energy calculation, force evaluation, and force-matching training.
    \item Across Defective Bilayer Graphene, Formate Decomposition, and Zeolite, SpeedForce achieves competitive energy and force prediction accuracy with only 0.94M parameters. It also achieves up to a $72.7\times$ speedup in energy-and-force inference at matched system sizes and scales to $8.8\times$ the largest system size reached by any baseline. 
\end{enumerate}
\section{Background}
\label{sec:background}

\subsection{Neural Network Interatomic Potentials}
\label{sec:nnip}
NNIPs aim to model the potential energy surface of molecular systems at a cost that scales linearly with the number of atoms \cite{behler2007generalized, schutt2017schnet}. Most formulations predict total potential energy by summing individual energy contributions from each atom. The atomic forces are then obtained by taking the negative gradient of this total energy with respect to atomic positions. To remain physically valid during molecular dynamics simulations, the model must respect Euclidean symmetries: the total predicted energy must stay invariant under 3D rotations, reflections, and translations, while the resulting atomic forces must rotate and reflect equivariantly with the system. Common approaches to enforcing these symmetries include spherical harmonic methods, scalar–vector methods, and local-frame methods. 

\subsection{Message Passing on the Radius Graph}
\label{sec:mpnn}
NNIPs in these three families commonly use message passing over a spatial radius graph. For a system of $N$ atoms, directed edges connect any pair of atoms separated by less than a cutoff distance $r_c$, reflecting the fact that atomic interactions decay with distance. We denote the total number of directed edges as $E$, and the neighbors of atom $i$ as $\mathcal{N}(i)$.

Each atom begins with a hidden state $\mathbf{h}_i \in \mathbb{R}^C$ embedded from its chemical element (a learned feature vector representing its element type). An interaction layer updates this state in two steps \cite{gilmer2017neural}:
\begin{align}
\label{eq:mp1}
\mathbf{m}_{ij} &= \phi\big(\mathbf{h}_i, \mathbf{h}_j, \mathbf{e}_{ij}\big), \\
\label{eq:mp2}
\mathbf{h}_i' &= \psi\Big(\mathbf{h}_i, \sum_{j \in \mathcal{N}(i)} \mathbf{m}_{ij}\Big).
\end{align}
First, a message function $\phi$ computes a directed message along each edge using the states of atoms $i$ and $j$ together with pairwise geometric features $\mathbf{e}_{ij}$. Conceptually, this message encapsulates how neighbor $j$'s chemical state and relative spatial orientation perturb atom $i$. Next, an update function $\psi$ combines the receiving atom's state with the sum of incoming messages. Stacking $L$ such interaction layers lets information propagate across $L$ neighbor hops. Finally, a readout block maps each atom's final state to an individual energy, and summing these atomic energies yields the system's total potential energy.

\subsection{Spherical Harmonic Methods}
\label{sec:harmonics}
Spherical harmonic approaches formulate equivariance in continuous function space, expanding angular dependencies over spherical harmonic bases. Specifically, this paradigm achieves strict equivariance by storing features as irreducible representations of $SO(3)$, the group of 3D rotations, and coupling them with the Clebsch--Gordan tensor product \cite{thomas2018tensor, geiger2022e3nn}. Models such as NequIP and MACE \cite{batzner2022nequip, batatia2022mace} use this construction to guarantee exact equivariance. However, angular selection rules make these tensor products sparse contractions instead of dense matrix multiplications, leaving the high-throughput tensor cores on modern GPUs largely idle \cite{pmlr-v267-lee25l}. In addition, a naive implementation of the full Clebsch--Gordan tensor product has arithmetic complexity $O(L^6)$ in the maximum angular degree $L$ \cite{passaro2023escn}. Because raising $L$ is the primary way to improve accuracy in these models \cite{batzner2022nequip, musaelian2023allegro}, scaling up model capacity comes at a steep hardware efficiency cost.

\subsection{Local-Frame Methods}
\label{sec:frames}
Local-frame methods also achieve rotation equivariance, but operate directly in 3D space, preserving this symmetry through local coordinate frames \cite{du2023new,du2021se, alphanet}. One such frame is defined for each interacting pair \((i, j)\) using the interatomic displacement and cross products with the neighborhood centroid \(\bar{\mathbf{x}}_i\):
\begin{align}
\label{eq:frame1}
\hat{\mathbf{e}}^1_{ij} &=
  \frac{\mathbf{x}_i - \mathbf{x}_j}{\|\mathbf{x}_i - \mathbf{x}_j\|}, \\
\label{eq:frame2}
\hat{\mathbf{e}}^2_{ij} &=
  \frac{(\mathbf{x}_i - \bar{\mathbf{x}}_i) \times (\mathbf{x}_j - \bar{\mathbf{x}}_i)}
       {\|(\mathbf{x}_i - \bar{\mathbf{x}}_i) \times (\mathbf{x}_j - \bar{\mathbf{x}}_i)\|}, \\
\label{eq:frame3}
\hat{\mathbf{e}}^3_{ij} &=
  \frac{(\mathbf{x}_i - \mathbf{x}_j) \times \big((\mathbf{x}_i - \bar{\mathbf{x}}_i) \times (\mathbf{x}_j - \bar{\mathbf{x}}_i)\big)}
       {\|\mathbf{x}_i - \mathbf{x}_j\|\; \|(\mathbf{x}_i - \bar{\mathbf{x}}_i) \times (\mathbf{x}_j - \bar{\mathbf{x}}_i)\|}.
\end{align}
Because this approach bypasses spherical harmonics entirely, its computational cost does not grow with angular resolution, significantly lowering the total operation count compared to analytic tensor products. However, constructing frames and projecting features onto them add per-edge computation. Storing the projected features can also increase memory use and traffic \cite{du2023new,du2021se,alphanet}.

\subsection{Scalar-Vector Methods}
Scalar–vector methods simplify spatial message passing by avoiding the higher-order tensor products used in spherical harmonic models and the explicit frame construction and projection used in local-frame methods. They represent each atom using invariant scalar features and equivariant vector features \cite{schutt2021painn,tholke2022torchmd}. During message passing, learned weights combine directional information stored at neighboring atoms with the directions between them to form equivariant messages. Although promising, current methods store per-edge weights and weighted messages before aggregation, which can still generate large intermediate tensors and increase memory use and traffic.

\section{Memory Costs of Equivariant Message Passing}
\label{sec:fusion}

Lowering the operation count of an interaction does not necessarily reduce its runtime, as execution also depends on the intermediate data transferred between operations. GPUs provide fast, limited-capacity on-chip storage through registers and shared memory, while larger tensors reside in off-chip global memory. Intermediate tensors exchanged between separate kernels are written to global memory and subsequently reloaded. When these transfers dominate execution time, reducing intermediate storage and memory traffic becomes essential to improving performance.

In implementations that separate message evaluation from aggregation, the message function $\phi$ (Equation \ref{eq:mp1}) first produces messages for all $E$ edges. A subsequent reduction aggregates these messages into the $N$ receiving atoms through Equation \ref{eq:mp2}. When the messages and node updates have the same feature layout, the materialized message tensor contains $\bar{n} = E/N$ times as many entries as the corresponding node tensor. Writing and reading this expanded representation introduces substantial memory traffic, even when the arithmetic required to evaluate each message is relatively inexpensive.

Kernel fusion can avoid materializing the final message tensor by computing each edge contribution and immediately accumulating it into the receiving atom's update. However, this does not address the core problem, because message construction may involve several stages, including geometric transformations, feature projections, and nonlinear operations. These stages can produce additional edge representations before aggregation begins. Fusing operations within individual stages removes their internal intermediates but leaves the tensors exchanged between stages. Consequently, combining the final message evaluation and aggregation does not necessarily eliminate the large edge tensors generated throughout the interaction.

Force evaluation extends this problem beyond the forward pass. Because atomic forces are obtained by differentiating the predicted energy with respect to atomic positions, execution also depends on the activations retained for differentiation and the intermediate gradients produced during the backward pass. Reducing forward message storage alone therefore does not address the full cost of evaluating an interatomic potential. Ultimately, the central challenge is to limit intermediate storage throughout message construction, aggregation, and differentiation while preserving the directional information needed for accurate energy and force prediction.

\section{SpeedForce}
\label{sec:method}

We now introduce \textit{SpeedForce}, an equivariant interatomic potential built around a novel SpeedForce Message Passing (\textit{SFMP}) block. This block separates dense projections of atomic states from pairwise geometric gating, allowing intermediate edge features to be computed and consumed on chip as each message is formed and accumulated.

\subsection{Architecture and Notation}
\label{sec:notation}

A molecular configuration consists of $N$ atoms with atomic numbers $z_i$ and positions $\mathbf{x}_i \in \mathbb{R}^3$. Placing edges between all pairs within a radial cutoff $r_c$ produces a graph with $E$ directed edges. For each directed edge $e = (i,j)$, we let $r_{ij} = \Vert{}\mathbf{x}_j - \mathbf{x}_i\Vert{}$ denote the interatomic distance and isolate its orientation using the unit displacement vector:
\begin{equation}
\label{eq:unitvec}
\hat{\mathbf{e}}_{ij} = \frac{\mathbf{x}_j - \mathbf{x}_i}{r_{ij}} .
\end{equation}
This vector $\hat{\mathbf{e}}_{ij}$ encodes the pure spatial direction from atom $i$ to atom $j$, keeping its magnitude separate from its orientation.

Distance information is captured separately by a radial gate that scales each neighbor’s contribution based on its distance. To make each neighbor's contribution go smoothly to zero as $r_{ij}$ approaches the cutoff $r_c$, we use the cosine envelope $u(r)$ in Equation~\ref{eq:envelope} \cite{schutt2021painn}. We expand the scalar distance $r_{ij}$ using a trainable Bessel basis $\mathbf{b}$ \cite{gasteiger2020dimenet}. The basis functions oscillate at different frequencies, providing features that vary over different length scales as the interatomic distance changes. We transform the basis values with an MLP and scale the resulting features by $u(r_{ij})$. The learned, bias-free projection \(\mathbf{W}_r\) maps the scaled radial features to the \(H\)-dimensional gate \(\mathbf{R}_{ij}\), as shown in Equation~\ref{eq:radialgate}.
\begin{equation}
\label{eq:envelope}
u(r)=
\begin{cases}
\frac{1}{2}\left(\cos\left(\frac{\pi r}{r_c}\right)+1\right), & 0\le r<r_c,\\
0, & r\ge r_c.
\end{cases}
\end{equation}
\begin{equation}
\label{eq:radialgate}
\mathbf{R}_{ij} = \mathbf{W}_r\, u(r_{ij})\,
                  \mathrm{MLP}\big(\mathbf{b}(r_{ij})\big)
                  \;\in\; \mathbb{R}^{H}.
\end{equation}
The radial gate $\mathbf{R}_{ij}$ scales atom $j$'s contribution to atom $i$'s update as a function of their separation. Because both $\hat{\mathbf{e}}_{ij}$ and $\mathbf{R}_{ij}$ depend solely on static atomic positions rather than evolving hidden states, they are evaluated once per configuration and reused across all network layers.
\begin{table}[t]
\centering
\small
\begin{tabular}{ll}
\toprule
Symbol & Meaning \\
\midrule
$N$, $E$          & atoms, directed edges \\
$\bar{n}$         & mean coordination number, $E/N$ \\
$r_c$             & radial cutoff \\
$z$               & atomic number (element type) \\
$\mathbf{x}$      & Cartesian coordinates, $N \times 3$ \\
$C$               & hidden width \\
$H$               & number of attention heads \\
$D_k$, $D_v$      & query/key and value head width \\
$\gamma$          & query and key expansion factor \\
$\mathbf{X}$      & invariant scalar state, $N \times C$ \\
$\vec{\mathbf{V}}$ & directional state, $N \times 3 \times C$ \\
$\mathbf{R}$      & per-head radial gate, $E \times H$ \\
$\hat{\mathbf{e}}$ & unit displacement, $E \times 3$ \\
$\odot$           & elementwise product \\
\bottomrule
\end{tabular}
\caption{Notation used throughout the paper.}
\label{tab:notation}
\end{table}

Each atom maintains a scalar state $\mathbf{X}_i \in \mathbb{R}^{C}$ for predicting its contribution to the total energy and a directional state $\vec{\mathbf{V}}_i \in \mathbb{R}^{3 \times C}$ for capturing the spatial arrangement of its neighbors. The scalar state is unchanged by rotations and reflections, while the directional state rotates and reflects with the system. Both states are translation-invariant because the model uses relative interatomic displacements, which are unchanged by a uniform shift of all atoms. Each layer extracts invariant features from the directional state and uses them to update the scalar state, allowing the energy prediction to depend on the arrangement of the neighbors. Table \ref{tab:notation} summarizes the key notation used throughout this paper.

The forward pass begins by initializing the scalar state $\mathbf{X}_i$ with an embedding of the atomic number $z_i$, while the directional state $\vec{\mathbf{V}}_i$ is set to zero. These representations are updated across $L$ identical layers. Finally, an element-scaled readout module maps each atom's final scalar state to an individual atomic energy. Summing these atomic contributions yields the total potential energy of the configuration, and atomic forces are obtained by differentiating this total energy with respect to atomic positions $\mathbf{x}_i$.

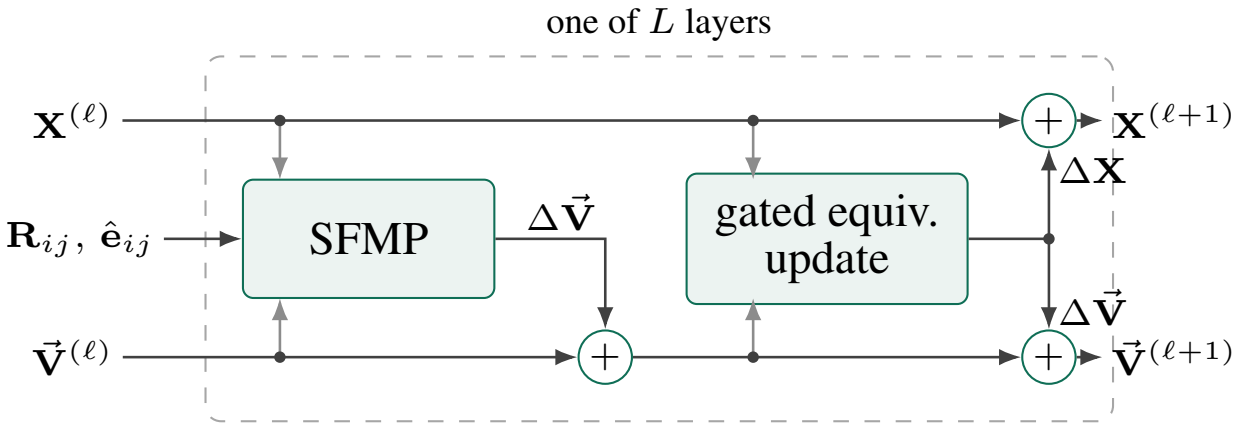
\begin{figure}[h]
\centering
\resizebox{\columnwidth}{!}{%
\begin{tikzpicture}[
  >={Latex[length=1.5mm]},
  blk/.style={draw=sfteal, fill=sfteal!8, rounded corners=2pt,
              align=center, inner sep=4pt, font=\small},
  op/.style={draw=sfteal, fill=white, circle, inner sep=0.8pt,
             font=\scriptsize},
  rail/.style={draw=black!75, ->, line width=0.5pt},
  tap/.style={draw=black!45, ->, line width=0.5pt},
  lbl/.style={font=\scriptsize, inner sep=1.5pt}
]

  \node[lbl] (xin)  at (0.30,1.60) {$\mathbf{X}^{(\ell)}$};
  \node[lbl] (vin)  at (0.30,0.00) {$\vec{\mathbf{V}}^{(\ell)}$};
  \node[lbl] (edge) at (0.35,0.80)
        {$\mathbf{R}_{ij},\,\hat{\mathbf{e}}_{ij}$};
  \node[lbl] (xout) at (7.75,1.60) {$\mathbf{X}^{(\ell+1)}$};
  \node[lbl] (vout) at (7.75,0.00) {$\vec{\mathbf{V}}^{(\ell+1)}$};

  \node[blk, minimum width=1.7cm, minimum height=0.8cm]
        (sfmp) at (2.30,0.80) {SFMP};
  \node[blk, minimum width=1.9cm, minimum height=0.8cm]
        (geu)  at (5.40,0.80) {gated equiv.\\[-1pt] update};
  \node[op] (p1) at (3.90,0.00) {$+$};
  \node[op] (p2) at (6.90,0.00) {$+$};
  \node[op] (p3) at (6.90,1.60) {$+$};

  \draw[rail] (xin.east) -- (p3.west);
  \draw[rail] (p3.east)  -- (xout.west);
  \draw[rail] (vin.east) -- (p1.west);
  \draw[rail] (p1.east)  -- (p2.west);
  \draw[rail] (p2.east)  -- (vout.west);

  \draw[rail] (edge.east) -- (sfmp.west);
  \draw[tap]  (1.70,1.60) -- (1.70,1.20);
  \draw[tap]  (1.70,0.00) -- (1.70,0.40);
  \fill[black!75] (1.70,1.60) circle (1.1pt);
  \fill[black!75] (1.70,0.00) circle (1.1pt);
  \draw[rail] (sfmp.east) -| (p1.north)
        node[lbl, pos=0.30, above] {$\Delta\vec{\mathbf{V}}$};

  \draw[tap]  (4.90,1.60) -- (4.90,1.20);
  \draw[tap]  (4.90,0.00) -- (4.90,0.40);
  \fill[black!75] (4.90,1.60) circle (1.1pt);
  \fill[black!75] (4.90,0.00) circle (1.1pt);
  \draw[rail] (geu.east) -- (6.90,0.80) -- (p3.south)
        node[lbl, pos=0.75, right] {$\Delta\mathbf{X}$};
  \draw[rail] (6.90,0.80) -- (p2.north)
        node[lbl, pos=0.75, right] {$\Delta\vec{\mathbf{V}}$};
  \fill[black!75] (6.90,0.80) circle (1.1pt);

  \begin{pgfonlayer}{background}
    \node[draw=black!35, dashed, rounded corners=3pt, inner sep=7pt,
          fit=(sfmp)(geu)(p1)(p2)(p3)] (layer) {};
  \end{pgfonlayer}
  \node[lbl, anchor=south] at ($(layer.north)+(0,0.04)$)
        {one of $L$ layers};

\end{tikzpicture}}
\caption{One layer of SpeedForce. The two atomic states run left to right and
carry the residual path. SFMP reads both states and the two per-edge
quantities, and writes only the directional state. The gated equivariant update
reads both and writes both, and is the only route by which the arrangement
recorded in $\vec{\mathbf{V}}$ reaches $\mathbf{X}$.}
\label{fig:arch}
\end{figure}

As shown in Figure \ref{fig:arch}, each layer consists of two sequential blocks connected by residual connections. The first is the SFMP block (Sections \ref{sec:gating} and \ref{sec:message}), which uses both atomic states along with geometric edge features $\mathbf{R}_{ij}$ and $\hat{\mathbf{e}}_{ij}$ to update only the directional state. In this step, each atom accumulates directional messages weighted by its neighbors. The second is a gated equivariant update block \cite{schutt2021painn} (detailed in Appendix \ref{app:model}), which uses the updated $\vec{\mathbf{V}}_i$ to refresh both the scalar and directional states together. This node-level update extracts invariant geometric information from the directional state and mixes it into the scalar state, allowing the 3D neighborhood structure to inform the final energy prediction.

\subsection{Chemistry and Distance}
\label{sec:gating}

Within each SFMP block, an edge gate weights each neighbor's contribution to the receiving atom's update. We construct this weight from two factors: the chemical and state identity of the two atoms, and their separation distance. The first factor compares the two atoms using a query and a key:
\begin{align}
\label{eq:q}
\mathbf{Q} &= \mathbf{W}_{q}\,\mathbf{X}', \\
\label{eq:k}
\mathbf{K} &= \mathbf{W}_{k}\,\mathbf{X}',
\end{align}
where $\mathbf{X}'$ is the scalar state after layer normalization. Here, the query represents the receiving atom $i$ and the key represents the sending neighbor $j$. Because both projections depend only on individual atomic states, they are evaluated once per atom ($N$ times) and reused across all incident edges, rather than recomputed across all $E$ edges. We split the query and key features into \(H\) groups, called attention heads. Each head compares its own group of query and key features to score the neighbor, then uses the corresponding entry of \(\mathbf{R}_{ij}\) to scale the resulting weight.

For each edge $(i,j)$, the attention score and the combined gate are defined as:
\begin{equation}
\label{eq:score}
s_{ij} = \frac{\mathbf{Q}_i \cdot \mathbf{K}_j}{\sqrt{D_k}}
   \;\in\; \mathbb{R}^{H},
\end{equation}
\begin{equation}
\label{eq:gate}
\mathbf{a}_{ij} = \sigma(s_{ij}) \odot \mathbf{R}_{ij}
   \;\in\; \mathbb{R}^{H}.
\end{equation}
The sigmoid function scales the interaction based on atomic states, while the radial gate $\mathbf{R}_{ij}$ scales it based on distance. A chemically favorable pair near the cutoff radius is smoothly extinguished to zero by the radial envelope, while the learned state gate can attenuate interactions even at short distances.

We use an independent sigmoid per edge rather than a neighborhood softmax. Softmax forces the weights across all neighbors to sum to one, treating neighbor interactions as a competition. However, there is no physical requirement that contributions from neighboring atoms share a fixed total weight. A distant neighbor entering the cutoff sphere should not weaken the contribution of an existing chemical bond simply by being present. The sigmoid evaluates each pairwise interaction independently, allowing the radial gate to enforce spatial locality.

The gate $\mathbf{a}_{ij}$ is a vector of width $H$ rather than a single scalar. Physical interactions between atoms operate on multiple distinct scales: short-range steric repulsion, covalent bonding, and longer-range dispersion forces occur simultaneously and contribute differently to the potential energy. A single scalar gate would force all channels to share a single compromise weight. Providing $H$ independent heads allows the model to weight the pair differently across distinct physical components of the interaction.

The query and key tensors are partitioned across heads such that $H D_k = \gamma C$, giving $\mathbf{Q}_i, \mathbf{K}_i \in \mathbb{R}^{H \times D_k}$. The dot product in Equation \ref{eq:score} evaluates along the $D_k$ feature dimensions of each head, producing one scalar score per head. The expansion factor $\gamma$ decouples the capacity of this matching step from the main hidden width $C$. This lets each head use more query and key features to compare the two atoms while keeping the hidden states passed between layers at width $C$. Similarly, the radial gate $\mathbf{R}_{ij} \in \mathbb{R}^H$ provides an independent distance-dependent response for each head. This allows the network to learn $H$ distinct spatial profiles: heads whose weights drop to zero well within the cutoff radius can specialize in short-range interactions, while heads that remain active out to $r_c$ can capture longer-range effects.

\subsection{Equivariant Message}
\label{sec:message}

While the gate determines the interaction strength, the transmitted content comes from a third projection of the normalized scalar state, the value tensor:
\begin{equation}
\label{eq:v}
\mathbf{V} = \mathbf{W}_{v}\,\mathbf{X}' ,
\end{equation}
partitioned across heads with $H D_v = 2C$, so that each head carries $D_v$ channels and the full projection spans twice the hidden dimension. Because both the gate $\mathbf{a}_{ij}$ and the value $\mathbf{V}_j$ are scalar and rotationally invariant, their elementwise product cannot update the directional state $\vec{\mathbf{V}}_i$ on its own. To produce an equivariant update, these scalar values must modulate 3D geometric vectors.

An edge provides two such directional sources: the orientation of the edge itself, and the directional features already accumulated by the sending neighbor. We split the value tensor and gate heads into two equal halves to control these two geometric components independently. Denoting the first $H/2$ heads as $\mathrm{lo}$ and the remaining $H/2$ heads as $\mathrm{hi}$, the two scalar messages are defined as:
\begin{align}
\label{eq:msg1}
\mathbf{m}^1_{ij} &= \mathbf{V}^{\text{lo}}_j \odot
                     \mathbf{a}^{\text{lo}}_{ij}, \\
\label{eq:msg2}
\mathbf{m}^2_{ij} &= \mathbf{V}^{\text{hi}}_j \odot
                     \mathbf{a}^{\text{hi}}_{ij},
\end{align}
Because each half contains $H/2$ heads of width $D_v$, both $\mathbf{m}^1_{ij}$ and $\mathbf{m}^2_{ij}$ match the full hidden width $(H D_v / 2 = C)$. Splitting the heads in this way allows the network to steer neighbor features along the interatomic displacement while independently modulating or suppressing the neighbor's existing directional state.

Both parts feed the single aggregated update in Equation \ref{eq:dvec}:
\begin{equation}
\label{eq:dvec}
\Delta\vec{\mathbf{V}}_i =
  \left[
  \sum_{j \in \mathcal{N}(i)} \frac{1}{\sqrt{C}}
  \left( \frac{1}{\sqrt{3}}\, \vec{\mathbf{V}}_j \odot \mathbf{m}^1_{ij}
       + \hat{\mathbf{e}}_{ij} \big(\mathbf{m}^2_{ij}\big)^{\!\top} \right)
  \right]\mathbf{W}_o^{\top}.
\end{equation}
The two terms reach the same shape by different routes. In the first,
$\mathbf{m}^1$ multiplies $\vec{\mathbf{V}}_j$ channel by channel and is
applied identically to all three spatial components, which rescales the
directions the neighbor already holds without turning them. In the second,
$\hat{\mathbf{e}}_{ij}$ and $\mathbf{m}^2$ form an outer product, placing a
fresh copy of the edge direction in every channel with a weight of its own.
Since both products apply an invariant uniformly across the spatial axis, the result remains equivariant. The two scale factors rescale the contributions before aggregation. Finally, the linear projection $\mathbf{W}_o$ mixes features across the accumulated directional state. Because $\mathbf{W}_o$ is linear, placing it outside the summation evaluates the projection once per atom rather than once per incident edge.

Equivariance follows by construction. All factors in Equations \ref{eq:score}, \ref{eq:gate}, \ref{eq:msg1}, and \ref{eq:msg2} depend strictly on the invariant scalar states and interatomic distances $r_{ij}$. Geometric coordinates enter solely through relative displacement vectors in Equation \ref{eq:unitvec}. As a result, the update $\Delta\vec{\mathbf{V}}_i$ transforms equivariantly under physical rotations and reflections while remaining translation-invariant.

\subsection{On-Chip Message Computation}
\label{sec:onchip}

Computing and accumulating the directional messages in Equations \ref{eq:score}, \ref{eq:gate}, \ref{eq:msg1}, \ref{eq:msg2}, and
\ref{eq:dvec}, before applying the output projection $\mathbf{W}_o$, requires six operands: $\mathbf{Q}_i$, $\mathbf{K}_j$, $\mathbf{V}_j$, $\vec{\mathbf{V}}_j$, $\mathbf{R}_{ij}$, and $\hat{\mathbf{e}}_{ij}$. The query $\mathbf{Q}_i$ is indexed by the receiving atom $i$, so a thread block loads it into registers once and reuses it across the entire neighborhood $\mathcal{N}(i)$. The neighbor features $\mathbf{K}_j$, $\mathbf{V}_j$, and $\vec{\mathbf{V}}_j$ are already available when the traversal begins and can be loaded directly using the source index $j$. Finally, the radial gate $\mathbf{R}_{ij}$ and unit displacement $\hat{\mathbf{e}}_{ij}$ depend strictly on endpoint coordinates $\mathbf{x}_i$ and $\mathbf{x}_j$, allowing both to be evaluated once per configuration and reused across all network layers. Because no operand requires a reduction over the neighborhood before evaluation, the message computation and accumulation into $\Delta\vec{\mathbf{V}}_i$ fuse directly into a single GPU pass.

This organization also supports fused gradient computation. Given the block's inputs and upstream gradients, the backward kernel recomputes the required message intermediates as each neighbor is visited and immediately uses them to calculate gradient contributions. 
Section \ref{sec:kernels} describes these kernels and how they accumulate and store the resulting gradients.

\subsection{Training Objective}
\label{sec:training-objective}

We train SpeedForce on reference energies and atomic forces by minimizing a weighted sum of mean absolute errors (MAEs),
\begin{equation}
\mathcal{L} = \lambda_E \mathcal{L}_E + \lambda_F \mathcal{L}_F,
\end{equation}
where $\lambda_E = 1$ and $\lambda_F = 100$ for our experiments. The energy and force losses are given by
\begin{align}
\mathcal{L}_E &= \operatorname{MAE}(\mathcal{E}, \mathcal{E}^{\mathrm{ref}}), \\
\mathcal{L}_F &= \operatorname{MAE}(\mathbf{F}, \mathbf{F}^{\mathrm{ref}}).
\end{align}
The energy loss averages absolute errors in total energy across configurations in the batch. The force loss averages absolute errors over all atoms in the batch and their three Cartesian force components.

SpeedForce computes the force on atom $i$ as $\mathbf{F}_i = -\nabla_{\mathbf{x}_i}\mathcal{E}$, the negative gradient of the predicted total energy with respect to the atom's position. Backpropagating the force loss therefore requires differentiating this energy gradient with respect to the model parameters. This step uses the second-order backward kernel described in Section~\ref{sec:doublebwd}.

\section{Fused Kernels}
\label{sec:kernels}

We implement the message computation and aggregation described in Section \ref{sec:onchip}, together with their backward and second-order backward passes, as fused GPU kernels in Triton \cite{tillet2019triton}. Within the SFMP block, standard PyTorch operations handle layer normalization, the linear projections in Equations \ref{eq:q}, \ref{eq:k}, and \ref{eq:v}, and the output map $\mathbf{W}_o$ in Equation \ref{eq:dvec}.

We assign each destination atom $i$ to a dedicated thread block and store its neighbors in compressed sparse row (CSR) format. This representation uses two arrays: a source index array $\mathbf{s}\in\mathbb{Z}^{E}$ containing the neighboring atom indices, and an offset array $\mathbf{p}\in\mathbb{Z}^{N+1}$ marking where each destination's neighbor list begins. Each destination's neighbors occupy consecutive entries in $\mathbf{s}$. Specifically, $\mathbf{p}_i$ marks the start of atom $i$'s list, and $\mathbf{p}_{i+1}$ marks the start of the next destination's list. Because these lists are stored consecutively without gaps, $\mathbf{p}_{i+1}-\mathbf{p}_i$ gives the number of neighbors of atom $i$. The index $e$ identifies a position in the full edge list and does not restart for each destination. At each position, the thread block reads $j=\mathbf{s}_e$ to obtain the source atom index. The kernel uses $j$ to load source atom features and $e$ to load edge features. Accordingly, $\mathbf{R}_e$ and $\hat{\mathbf{e}}_e$ denote the pairwise features previously written as $\mathbf{R}_{ij}$ and $\hat{\mathbf{e}}_{ij}$, stored in the same order as $\mathbf{s}$.

Our periodic graph builder already groups edges by destination, so no sorting is needed. We construct $\mathbf{p}$ by taking the cumulative sum of neighbor counts and prepending zero. The CSR structure is prepared once per model forward pass and reused across all message-passing layers.

\subsection{Forward Kernel}
\label{sec:fwd}

\begin{algorithm}[t]
  \small
  \caption{SpeedForce fused forward pass.}
  \label{alg:fwd}
  \begin{algorithmic}[1]
    \Require $\mathbf{Q}, \mathbf{K} \in \mathbb{R}^{N \times H \times D_k}$,
             $\mathbf{V} \in \mathbb{R}^{N \times H \times D_v}$,
             $\vec{\mathbf{V}} \in \mathbb{R}^{N \times 3 \times C}$,
             $\mathbf{R} \in \mathbb{R}^{E \times H}$,
             $\hat{\mathbf{e}} \in \mathbb{R}^{E \times 3}$,
             row pointer $\mathbf{p}$ and source array $\mathbf{s}$ in global
             memory.
    \State Launch one thread group per destination atom $i \in [1, N]$.
    \For{$1 \leq i \leq N$ \textbf{in parallel}}
      \State Load $\mathbf{Q}_i$ into registers
      \State Initialize $\mathbf{A}_0, \mathbf{A}_1, \mathbf{A}_2 \gets 0
             \in \mathbb{R}^{H/2 \times D_v}$ in registers
      \For{$\mathbf{p}_i \leq e < \mathbf{p}_{i+1}$}
        \State $j \gets \mathbf{s}_e$
        \State Load $\mathbf{K}_j, \mathbf{V}_j, \vec{\mathbf{V}}_j,
               \mathbf{R}_e, \hat{\mathbf{e}}_e$ from global memory
        \State $s \gets \mathrm{rowsum}(\mathbf{Q}_i \odot \mathbf{K}_j)
               / \sqrt{D_k}$
        \State $\mathbf{a} \gets \sigma(s) \odot \mathbf{R}_e$
        \State $\mathbf{m}^1 \gets \mathbf{V}^{\text{lo}}_j
               \odot \mathbf{a}^{\text{lo}}$
        \State $\mathbf{m}^2 \gets \mathbf{V}^{\text{hi}}_j
               \odot \mathbf{a}^{\text{hi}}$
        \For{$d = 0, 1, 2$}
            \State $\mathbf{A}_d \mathrel{+}= \frac{1}{\sqrt{C}} \left(
                   \frac{\vec{\mathbf{V}}_{j,d} \odot \mathbf{m}^1}{\sqrt{3}}
                   + \hat{\mathbf{e}}_{e,d}\, \mathbf{m}^2 \right)$
        \EndFor
      \EndFor
      \State Write $\mathbf{A}_{0:2}$ to $\mathbf{Z}_i$ in global memory
    \EndFor
    \State \Return $\mathbf{Z}$
  \end{algorithmic}
\end{algorithm}

At a high level, Algorithm \ref{alg:fwd} launches one thread group per atom, with each group traversing its assigned row of the CSR neighbor list. Because the query $\mathbf{Q}_i$ is private to destination atom $i$, the thread group loads it once into registers (line 3) and reuses it across all neighbors in that row. All remaining operands belong strictly to either source neighbor $j$ or incident edge $e$, streaming directly from global memory as the loop traverses the neighborhood (line 7).

Accumulating messages directly in registers avoids writing and reading the full edge-message tensor in global memory, addressing the aggregation traffic described in Section \ref{sec:fusion}. Within each loop iteration, lines 8--11 evaluate the score, gate, and split message features on the fly, consuming each intermediate immediately after generation. Consequently, the per-edge evaluation chain of Equations \ref{eq:score}--\ref{eq:msg2} resides entirely in registers, and the $E \times 3 \times C$ intermediate message tensor of Equation \ref{eq:dvec} is never materialized to off-chip memory. Each edge update is folded directly into on-chip accumulators upon generation (line 13) and written to global memory only once per atom upon loop termination (line 16). Because destination atom $i$ is owned exclusively by a single
thread group, this final write requires only an ordinary store, completing the fused forward kernel without atomic operations.

\subsection{Backward Kernel}
\label{sec:bwd}

\begin{algorithm}[t]
  \small
  \caption{SpeedForce fused backward pass.}
  \label{alg:bwd}
  \begin{algorithmic}[1]
    \Require Forward inputs, CSR structure, and the upstream gradient
             $\bar{\mathbf{G}} \in \mathbb{R}^{N \times 3 \times C}$ in global
             memory.
    \State Initialize $\mathbf{g}_K, \mathbf{g}_V, \mathbf{g}_{\vec{V}} \gets 0$
           and allocate $\mathbf{g}_Q, \mathbf{g}_R, \mathbf{g}_{\hat{\mathbf{e}}}$.
    \State Launch one thread group per destination atom $i \in [1, N]$.
    \For{$1 \leq i \leq N$ \textbf{in parallel}}
      \State Load $\mathbf{Q}_i$ and $\bar{\mathbf{G}}_i$ into registers
      \State Initialize $\mathbf{B} \gets 0 \in \mathbb{R}^{H \times D_k}$
             in registers
      \For{$\mathbf{p}_i \leq e < \mathbf{p}_{i+1}$}
        \State $j \gets \mathbf{s}_e$
        \State Load $\mathbf{K}_j, \mathbf{V}_j, \mathbf{R}_e$ from global memory
        \State $s \gets \mathrm{rowsum}(\mathbf{Q}_i \odot \mathbf{K}_j) / \sqrt{D_k}$
        \State $\sigma \gets \mathrm{sigmoid}(s)$
        \State $\mathbf{a} \gets \sigma \odot \mathbf{R}_e$
        \State $\mathbf{m}^1 \gets \mathbf{V}^{\text{lo}}_j \odot \mathbf{a}^{\text{lo}}$
        \State $\mathbf{m}^2 \gets \mathbf{V}^{\text{hi}}_j \odot \mathbf{a}^{\text{hi}}$
        \State Initialize $\mathbf{G}^1, \mathbf{G}^2 \gets 0 \in \mathbb{R}^{H/2 \times D_v}$
        \For{$d = 0, 1, 2$}
          \State Load $\vec{\mathbf{V}}_{j,d}$ and $\hat{\mathbf{e}}_{e,d}$
          \State $\mathbf{G}^1 \mathrel{+}= \bar{\mathbf{G}}_{i,d} \odot \vec{\mathbf{V}}_{j,d} / \sqrt{C}$
          \State $\mathbf{G}^2 \mathrel{+}= \hat{\mathbf{e}}_{e,d}\, \bar{\mathbf{G}}_{i,d} / \sqrt{C}$
          \State \textbf{atomic} $\mathbf{g}_{\vec{V},j,d} \mathrel{+}= \bar{\mathbf{G}}_{i,d} \odot \mathbf{m}^1 / \sqrt{3C}$
          \State \textbf{store} $\mathbf{g}_{\hat{\mathbf{e}},e,d} \gets \textstyle\sum_{\kappa} \bar{\mathbf{G}}_{i,d} \odot \mathbf{m}^2 / \sqrt{C}$
        \EndFor
        \State $\mathbf{G}^{1:2} \gets [\,\mathbf{G}^1/\sqrt{3} \,\|\, \mathbf{G}^2\,]$
        \State $\mathbf{G}_a \gets \mathrm{rowsum}\big(\mathbf{G}^{1:2} \odot \mathbf{V}_j\big)$
        \State $t \gets \mathbf{G}_a \odot \mathbf{R}_e \odot \sigma(1-\sigma) / \sqrt{D_k}$
        \State \textbf{atomic} $\mathbf{g}_{V,j} \mathrel{+}= \mathbf{G}^{1:2} \odot \mathbf{a}$
        \State \textbf{atomic} $\mathbf{g}_{K,j} \mathrel{+}= t\,\mathbf{Q}_i$
        \State \textbf{store} $\mathbf{g}_{R,e} \gets \mathbf{G}_a \odot \sigma$
        \State $\mathbf{B} \mathrel{+}= t\,\mathbf{K}_j$
      \EndFor
      \State \textbf{store} $\mathbf{g}_{Q,i} \gets \mathbf{B}$
    \EndFor
    \State \Return $\mathbf{g}_Q, \mathbf{g}_K, \mathbf{g}_V, \mathbf{g}_{\vec{V}}, \mathbf{g}_R, \mathbf{g}_{\hat{\mathbf{e}}}$
  \end{algorithmic}
\end{algorithm}

The backward pass represents the critical path in molecular dynamics simulations because atomic forces are negative energy gradients evaluated at every numerical integration step. Let $\bar{\mathbf{G}} \in \mathbb{R}^{N \times 3 \times C}$ denote the upstream gradient arriving at the accumulated messages before the output projection $\mathbf{W}_o$, and let $\sigma' = \sigma(s_{ij})\big(1 - \sigma(s_{ij})\big)$ denote the derivative of the sigmoid gate. The backward pass evaluates the intermediate gradients defined in Equations \ref{eq:bwd1} and \ref{eq:bwd2}:
\begin{align}
\label{eq:bwd1}
\mathbf{G}^1 &= \frac{1}{\sqrt{C}} \sum_{d} \bar{\mathbf{G}}_{i,d}
                \odot \vec{\mathbf{V}}_{j,d}, &
\mathbf{G}^2 &= \frac{1}{\sqrt{C}} \sum_{d} \bar{\mathbf{G}}_{i,d}\,
                \hat{\mathbf{e}}_{e,d}, \\
\label{eq:bwd2}
\mathbf{G}_a &= \mathrm{rowsum}\big(\mathbf{G}^{1:2} \odot \mathbf{V}_j\big), &
t &= \frac{\mathbf{G}_a \odot \mathbf{R}_e \odot \sigma'}{\sqrt{D_k}},
\end{align}
where $\mathbf{G}^{1:2} = [\,\mathbf{G}^1/\sqrt{3} \,\Vert{}\, \mathbf{G}^2\,]$ concatenates the two directional contributions along the channel dimension while absorbing the variance scaling from Equation \ref{eq:dvec}. The per-head factor $t \in \mathbb{R}^H$ represents the gradient with respect to the unscaled query-key dot product $\mathbf{Q}_i \cdot \mathbf{K}_j$, including the $1/\sqrt{D_k}$ factor from Equation \ref{eq:score}.

Algorithm \ref{alg:bwd} evaluates these gradients using the same CSR traversal and atom-to-thread-block mapping as the forward kernel, but produces gradients for six input tensors rather than a single state update. Lines 9--13 recompute the score, gate, and split message features on the fly rather than spilling them during the forward pass and reloading them from global memory. Once the node features and
geometric inputs for an edge are loaded into registers, these intermediates can be reconstructed using a query-key dot product, a sigmoid, and channelwise products, then immediately used to compute gradient contributions. This recomputation trades additional arithmetic for reduced intermediate storage and global memory traffic.

Each gradient tensor follows a memory access pattern tailored to its index space, maximizing on-chip register reuse and minimizing high-latency global memory traffic. Because the query belongs exclusively to destination atom $i$, its gradient $\mathbf{g}_{Q,i}$ accumulates in registers across the entire neighborhood loop (line 28) and commits to global memory via a single coalesced store upon row completion (line 30), eliminating redundant off-chip writes. Similarly, because each directed edge maps to exactly one thread block, the edge-indexed gradients $\mathbf{g}_{\hat{\mathbf{e}},e}$ and $\mathbf{g}_{R,e}$ write directly to global memory without atomic operations or write contention (lines 20 and 27).

In contrast, the gradients of the key, value, and directional states ($\mathbf{g}_{K,j}$, $\mathbf{g}_{V,j}$, and $\mathbf{g}_{\vec{V},j}$) belong to source neighbor $j$, which resides in the neighborhoods of multiple destination atoms processed concurrently. The kernel accumulates these updates using atomic additions in global memory, allowing multiple thread blocks to contribute to the same source atom's gradients (lines 19, 25, and 26).
\begin{table*}[t]
	\setlength{\tabcolsep}{2.5pt}
	\caption{Force MAE, Energy MAE, and model parameter comparison across Zeolite, Formate Decomposition, and Defected Graphene datasets. Best results per metric are in \textbf{bold} and second best are \underline{underlined}.}
	\label{tab:dataset_comparison}
	\centering
	\begin{small}
		\begin{sc}
			\begin{tabular}{l|ccc|ccc|ccc}
				\toprule
				\textbf{Model} & \multicolumn{3}{c}{\textbf{Zeolite}} & \multicolumn{3}{c}{\textbf{Formate Decomposition}} & \multicolumn{3}{c}{\textbf{Defected Graphene}} \\
				\cmidrule(lr){2-4} \cmidrule(lr){5-7} \cmidrule(lr){8-10}
				& Force & Energy & Params & Force & Energy & Params & Force & Energy & Params \\
				& \scriptsize(meV/\AA) & \scriptsize(meV) & & \scriptsize(meV/\AA) & \scriptsize(meV/atom) & & \scriptsize(meV/\AA) & \scriptsize(meV/atom) & \\
				\midrule
				NequIP \cite{batzner2022nequip} & \underline{17.1} & 19.2 & 8.6M & 47.3 & 0.50 & 4.3M & 60.2 & 1.9 & 2.6M \\
				MACE \cite{batatia2022mace} & 18.3 & 20.9 & 7.5M & 54.1 & \underline{0.31} & 3.8M & 32.7 & 1.4 & 2.3M \\
				Mattersim \cite{yang2024mattersimdeeplearningatomistic} & 22.1 & 24.4 & 5.0M & 46.8 & 0.45 & 5.0M & \textbf{28.3} & 1.7 & 5.0M \\
				GrACE \cite{GrACE} & 23.4 & 25.6 & 15.0M & 53.9 & 0.48 & 7.7M & 71.5 & 2.3 & 4.7M \\
				AlphaNet \cite{alphanet} & \textbf{15.9} & \underline{17.1} & 7.2M & 42.5 & \textbf{0.23} & 3.6M & 34.0 & \underline{1.2} & 2.2M \\
				\midrule
				\textbf{SpeedForce (Ours)} & \textbf{15.9} & \textbf{15.7} & \textbf{0.94M} & \textbf{34.8} & \textbf{0.23} & \textbf{0.94M} & \underline{30.8} & \textbf{1.1} & \textbf{0.94M} \\
				\bottomrule
			\end{tabular}
		\end{sc}
	\end{small}
\end{table*}

\subsection{Second-Order Backward Kernel}
\label{sec:doublebwd}

As described in Section~\ref{sec:training-objective}, computing the gradient of the force loss requires differentiating the predicted forces with respect to the model parameters. To differentiate through the custom backward kernel, PyTorch requires an explicit derivative implementation. Using a sequence of unfused operations for this derivative would reintroduce intermediate edge tensors during force-matching training.

We eliminate this execution split by analytically deriving the vector-Jacobian products (VJPs) of Algorithm \ref{alg:bwd} and implementing them in a dedicated third fused kernel (detailed in Appendix \ref{app:doublebwd}, Algorithm \ref{alg:dbwd}). The second-order backward kernel recomputes the required forward and first-order backward intermediates as each edge is visited. The resulting expressions use the same destination, source, and edge indices as the first backward pass, allowing Algorithm \ref{alg:dbwd} to preserve the CSR neighbor traversal and thread-block-to-atom mapping.

\section{Experiments}
\label{sec:experiments}

\subsection{Force and Energy Prediction Results}
\begin{figure*}[t]
\centering
\begin{subfigure}[t]{.41\textwidth}
\vspace{0pt}\centering
\begingroup
\pgfplotsset{every axis/.append style={
  font=\scriptsize, title style={font=\small},
  tick align=outside, tick pos=left, axis on top=false,
  major grid style={black!16}, minor grid style={black!7},
  grid=both, minor x tick num=8, minor y tick num=4,
  scaled ticks=false,
  legend style={draw=black!20,fill=white,font=\scriptsize,cells={anchor=west}}}}
\definecolor{AlphaNet}{HTML}{393b79}
\definecolor{GrACE}{HTML}{2ca02c}
\definecolor{MACE}{HTML}{d62728}
\definecolor{MatterSim}{HTML}{9467bd}
\definecolor{NequIP}{HTML}{8c564b}
\definecolor{SpeedForce}{HTML}{ff7f0e}
\begin{tikzpicture}[baseline=(main.north west)]
\begin{axis}[name=main,scale only axis,width=.82\linewidth,height=.492\linewidth,xmode=log,
  ymode=log,
  xlabel={System size (atoms)},ylabel={Mean inference time (ms)},
  xlabel style={inner sep=2pt}]
\addplot[color=AlphaNet,mark=square*,mark size=.9pt,line width=.8pt] coordinates {(1176,15.638478915207) (1764,19.282660889439) (2646,26.661281869747) (3528,34.212991106324) (4410,41.797951166518) (4704,44.299651053734) (5880,54.422282567248) (6272,57.677145814523) (7350,67.001856374554) (9408,84.783829422668) (11760,105.07949176244) (14112,125.53838926833) (16464,145.80708749127) (19208,169.51650979463) (21168,186.77444171626) (23520,207.28038907982) (24696,217.57542346604) (27440,240.93300260138) (28812,253.1866696896) (31360,275.19301313441) (33614,294.67841340229) (35280,309.81720844284) (41160,360.67853900604) (47040,412.34575712588) (52822,462.67827397678)};
\addplot[color=GrACE,mark=triangle*,mark size=.9pt,line width=.8pt] coordinates {(1176,17.643285449594) (1764,26.657047797926) (2646,37.401466001756) (3528,48.27047327999) (4410,58.986589545384) (4704,63.418416748755) (5880,76.005049375817) (6272,82.162479963154) (7350,95.772924553603) (9408,121.11272818875) (11760,150.89843352325) (14112,176.53999808244) (16464,205.65117532387) (19208,241.51589637622) (21168,262.93730388861) (23520,291.36636934709) (24696,307.96337847132) (27440,340.48173949122) (28812,357.98455581535) (31360,389.64877643157) (33614,417.15385813732) (35280,437.49274429865) (41160,516.63174030837) (47040,605.21126019303) (52822,677.58961152285)};
\addplot[color=MACE,mark=triangle*,mark size=.9pt,line width=.8pt,mark options={rotate=180}] coordinates {(1176,47.420552722178) (1764,68.111844570376) (2646,99.306119582616) (3528,130.18421628512) (4410,160.81673009321) (4704,170.36601328291) (5880,211.10177212395) (6272,224.3589725811) (7350,262.28186420631) (9408,333.41418455821) (11760,415.78009554651) (14112,501.36702181771) (16464,582.12679144926)};
\addplot[color=MatterSim,mark=diamond*,mark size=.9pt,line width=.8pt] coordinates {(1176,40.953023778275) (1764,55.949086812325) (2646,76.820155722089) (3528,100.20596522372) (4410,120.32469836995) (4704,129.778166092) (5880,159.06526101753) (6272,169.83586088754) (7350,197.82391928602) (9408,248.49667150993) (11760,310.70318864658) (14112,370.05487480201)};
\addplot[color=NequIP,mark=pentagon*,mark size=.9pt,line width=.8pt] coordinates {(1176,106.22446187772) (1764,152.46837898158) (2646,222.20463606063) (3528,290.32660145313) (4410,360.78979910817) (4704,382.04851967748) (5880,474.73402130418) (6272,505.19243974704) (7350,590.09689844679) (9408,750.55418165866) (11760,935.10855492204) (14112,1120.1380703831) (16464,1303.3508510096) (19208,1518.4534623288)};
\addplot[color=SpeedForce,mark=square*,mark size=.9pt,line width=.8pt] coordinates {(1176,5.2989143645391) (1764,5.076033808291) (2646,5.6819735793397) (3528,6.295002810657) (4410,6.8353448063135) (4704,6.7384291207418) (5880,7.9517932608724) (6272,8.2413879223168) (7350,9.3267414718866) (9408,11.436656420119) (11760,13.68854502216) (14112,15.902900393121) (16464,17.925903340802) (19208,20.957356365398) (21168,22.733201435767) (23520,25.134875997901) (24696,26.227300567552) (27440,28.76030926127) (28812,30.176296085119) (31360,32.458400353789) (33614,34.474721504375) (35280,36.674805986695) (41160,42.32359896414) (47040,47.931306087412) (52822,53.711085161194) (57624,58.432423323393) (62720,63.153009559028) (67914,68.697816831991) (74088,74.703131732531) (79380,79.646997479722) (90552,90.143806766719) (101920,101.36177157983) (112112,110.55821871851) (127008,125.04811389372) (142296,139.64296597987) (161700,158.30156977754) (182182,177.74518630467) (211680,206.17647988256) (241472,235.40853238665) (271656,264.80348657351) (311542,303.3441609703) (363090,354.56284186803) (412776,402.42906627245) (463050,452.39477066789)};
\addplot[only marks,red,mark=x,mark size=2pt,line width=.9pt,forget plot] coordinates {
(52822,462.67827397678) (52822,677.58961152285) (16464,582.12679144926) (14112,370.05487480201) (19208,1518.4534623288) (463050,452.39477066789)};
\end{axis}
\end{tikzpicture}
\endgroup\par
\caption{Energy-and-force inference latency.}
\label{fig:inference-scaling}
\end{subfigure}\hfill
\begin{subfigure}[t]{.41\textwidth}
\vspace{0pt}\centering
\begingroup
\pgfplotsset{every axis/.append style={
  font=\scriptsize, title style={font=\small},
  tick align=outside, tick pos=left, axis on top=false,
  major grid style={black!16}, minor grid style={black!7},
  grid=both, minor x tick num=8, minor y tick num=4,
  scaled ticks=false,
  legend style={draw=black!20,fill=white,font=\scriptsize,cells={anchor=west}}}}
\definecolor{AlphaNet}{HTML}{393b79}
\definecolor{GrACE}{HTML}{2ca02c}
\definecolor{MACE}{HTML}{d62728}
\definecolor{MatterSim}{HTML}{9467bd}
\definecolor{NequIP}{HTML}{8c564b}
\definecolor{SpeedForce}{HTML}{ff7f0e}
\begin{tikzpicture}[baseline=(main.north west)]
\begin{axis}[name=main,scale only axis,width=.82\linewidth,height=.492\linewidth,xmode=log,
  xlabel={System size (atoms)},ylabel={Peak reserved VRAM (GB)},
  xlabel style={inner sep=2pt}]
\addplot[color=AlphaNet,mark=square*,mark size=.9pt,line width=.8pt] coordinates {(1176,1.992) (1764,2.921) (2646,4.333) (3528,5.748) (4410,7.155) (4704,7.59) (5880,9.5) (6272,10.077) (7350,11.796) (9408,15.083) (11760,18.824) (14112,22.519) (16464,26.277) (19208,30.665) (21168,33.794) (23520,37.482) (24696,39.345) (27440,43.665) (28812,45.896) (31360,49.95) (33614,53.496) (35280,56.223) (41160,65.471) (47040,74.86) (52822,84.058)};
\addplot[color=GrACE,mark=triangle*,mark size=.9pt,line width=.8pt] coordinates {(1176,2.07) (1764,3.068) (2646,4.564) (3528,6.06) (4410,7.557) (4704,8.057) (5880,10.052) (6272,10.719) (7350,12.542) (9408,16.034) (11760,20.021) (14112,24.021) (16464,28.012) (19208,32.668) (21168,35.994) (23520,39.993) (24696,41.987) (27440,46.638) (28812,48.969) (31360,53.29) (33614,57.129) (35280,59.938) (41160,66.098) (47040,57.09) (52822,64.09)};
\addplot[color=MACE,mark=triangle*,mark size=.9pt,line width=.8pt,mark options={rotate=180}] coordinates {(1176,5.817) (1764,8.684) (2646,12.497) (3528,16.628) (4410,20.795) (4704,22.159) (5880,27.701) (6272,29.536) (7350,34.595) (9408,44.235) (11760,55.294) (14112,66.335) (16464,77.372)};
\addplot[color=MatterSim,mark=diamond*,mark size=.9pt,line width=.8pt] coordinates {(1176,6.535) (1764,9.706) (2646,14.37) (3528,19.03) (4410,23.801) (4704,25.153) (5880,31.619) (6272,33.728) (7350,39.775) (9408,50.239) (11760,62.529) (14112,75.124)};
\addplot[color=NequIP,mark=pentagon*,mark size=.9pt,line width=.8pt] coordinates {(1176,4.937) (1764,7.371) (2646,10.943) (3528,14.546) (4410,18.191) (4704,19.359) (5880,24.233) (6272,25.849) (7350,30.26) (9408,38.722) (11760,48.341) (14112,58.003) (16464,67.627) (19208,78.87)};
\addplot[color=SpeedForce,mark=square*,mark size=.9pt,line width=.8pt] coordinates {(1176,0.292) (1764,0.474) (2646,0.665) (3528,0.868) (4410,1.046) (4704,1.057) (5880,1.413) (6272,1.489) (7350,1.669) (9408,2.032) (11760,2.745) (14112,3.29) (16464,3.84) (19208,4.429) (21168,4.859) (23520,5.36) (24696,5.667) (27440,6.243) (28812,6.591) (31360,7.114) (33614,7.608) (35280,7.978) (41160,9.33) (47040,10.609) (52822,11.903) (57624,13.009) (62720,14.112) (67914,15.261) (74088,16.664) (79380,17.857) (90552,20.357) (101920,22.861) (112112,25.164) (127008,28.517) (142296,31.854) (161700,36.193) (182182,40.748) (211680,47.364) (241472,53.972) (271656,60.694) (311542,69.609) (363090,81.074) (412776,77.897) (463050,80.348)};
\addplot[only marks,red,mark=x,mark size=2pt,line width=.9pt,forget plot] coordinates {
(52822,84.058) (52822,64.09) (16464,77.372) (14112,75.124) (19208,78.87) (463050,80.348)};
\end{axis}
\end{tikzpicture}
\endgroup\par
\caption{Peak reserved GPU memory.}
\label{fig:memory-scaling}
\end{subfigure}\hfill
\begin{minipage}[t]{.14\textwidth}
\vspace{0pt}\centering
\begingroup
\pgfmathsetlengthmacro{\legendheight}{.492*.41/.14*\linewidth}
\pgfmathsetlengthmacro{\legendwidth}{\linewidth-2pt}
\begin{tikzpicture}[baseline=(legendtop)]
\coordinate (legendtop) at (0,0);
\draw[black!35,line width=.5pt] (0,0) rectangle (\legendwidth,-\legendheight);

\pgfmathsetlengthmacro{\entryy}{-0.1000*\legendheight}
\definecolor{AlphaNet}{HTML}{393b79}
\draw[AlphaNet,line width=.8pt] (4pt,\entryy)--(13pt,\entryy);
\draw[color=AlphaNet,mark=square*,mark size=.9pt,line width=.8pt] plot coordinates {(8.5pt,\entryy)};
\node[anchor=west,font=\scriptsize,inner sep=0pt] at (16pt,\entryy) {AlphaNet};

\pgfmathsetlengthmacro{\entryy}{-0.2333*\legendheight}
\definecolor{GrACE}{HTML}{2ca02c}
\draw[GrACE,line width=.8pt] (4pt,\entryy)--(13pt,\entryy);
\draw[color=GrACE,mark=triangle*,mark size=.9pt,line width=.8pt] plot coordinates {(8.5pt,\entryy)};
\node[anchor=west,font=\scriptsize,inner sep=0pt] at (16pt,\entryy) {GrACE};

\pgfmathsetlengthmacro{\entryy}{-0.3667*\legendheight}
\definecolor{MACE}{HTML}{d62728}
\draw[MACE,line width=.8pt] (4pt,\entryy)--(13pt,\entryy);
\draw[color=MACE,mark=triangle*,mark size=.9pt,line width=.8pt,mark options={rotate=180}] plot coordinates {(8.5pt,\entryy)};
\node[anchor=west,font=\scriptsize,inner sep=0pt] at (16pt,\entryy) {MACE};

\pgfmathsetlengthmacro{\entryy}{-0.5000*\legendheight}
\definecolor{MatterSim}{HTML}{9467bd}
\draw[MatterSim,line width=.8pt] (4pt,\entryy)--(13pt,\entryy);
\draw[color=MatterSim,mark=diamond*,mark size=.9pt,line width=.8pt] plot coordinates {(8.5pt,\entryy)};
\node[anchor=west,font=\scriptsize,inner sep=0pt] at (16pt,\entryy) {MatterSim};

\pgfmathsetlengthmacro{\entryy}{-0.6333*\legendheight}
\definecolor{NequIP}{HTML}{8c564b}
\draw[NequIP,line width=.8pt] (4pt,\entryy)--(13pt,\entryy);
\draw[color=NequIP,mark=pentagon*,mark size=.9pt,line width=.8pt] plot coordinates {(8.5pt,\entryy)};
\node[anchor=west,font=\scriptsize,inner sep=0pt] at (16pt,\entryy) {NequIP};

\pgfmathsetlengthmacro{\entryy}{-0.7667*\legendheight}
\definecolor{SpeedForce}{HTML}{ff7f0e}
\draw[SpeedForce,line width=.8pt] (4pt,\entryy)--(13pt,\entryy);
\draw[color=SpeedForce,mark=square*,mark size=.9pt,line width=.8pt] plot coordinates {(8.5pt,\entryy)};
\node[anchor=west,font=\scriptsize,inner sep=0pt] at (16pt,\entryy) {SpeedForce};

\pgfmathsetlengthmacro{\entryy}{-0.9000*\legendheight}
\draw[red,mark=x,mark size=2pt,line width=.9pt] plot coordinates {(8.5pt,\entryy)};
\node[anchor=west,font=\scriptsize,inner sep=0pt] at (16pt,\entryy) {OOM Point};
\end{tikzpicture}
\endgroup\par
\end{minipage}
\caption{Energy-and-force inference scaling with system size on periodic zeolite systems using an NVIDIA H100 GPU with cached GPU input graphs.}
\label{fig:system-scaling}
\end{figure*}
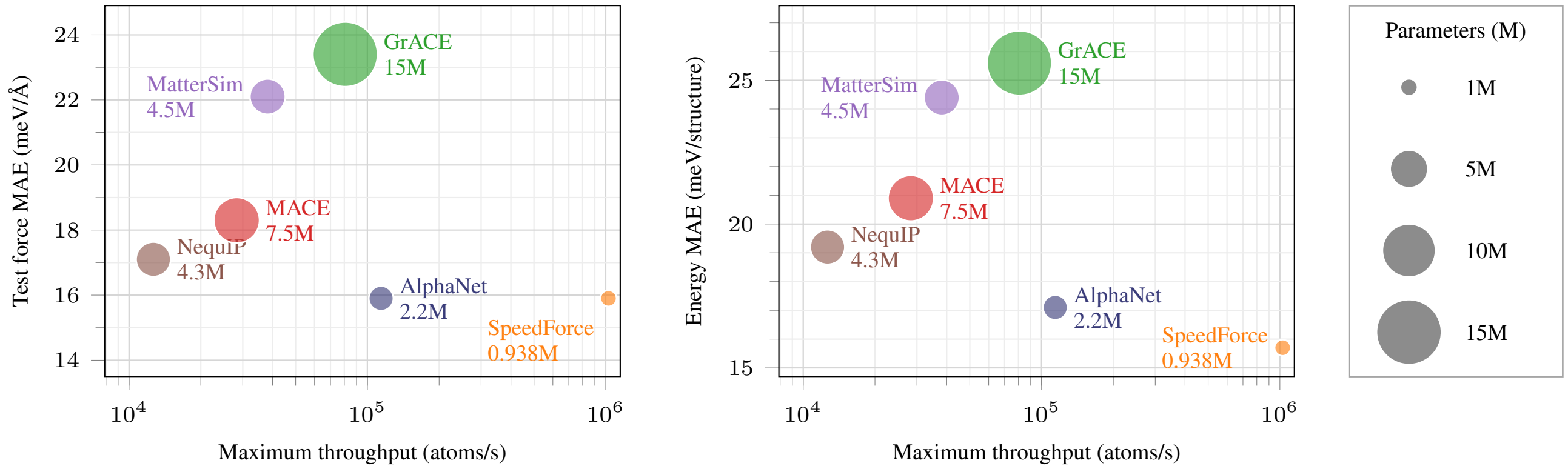

We evaluate SpeedForce on Defective Bilayer Graphene, Formate Decomposition, and Zeolite using reference energies and atomic forces from density functional theory (DFT) calculations \cite{yang2024mattersimdeeplearningatomistic, batzner2022nequip, alphanet}. We restrict the comparison to models that compute forces as the negative gradient of the predicted energy, ensuring that their energy and force predictions are consistent for molecular dynamics \cite{thompson2022lammps}. Baseline results are collected from \citet{alphanet} and include NequIP, MACE, MatterSim, GrACE, and AlphaNet \cite{batzner2022nequip, batatia2022mace, yang2024mattersimdeeplearningatomistic, GrACE, alphanet}. We train a separate SpeedForce model for each dataset on a single NVIDIA RTX 5090 GPU and report mean absolute error (MAE) on the corresponding test split. For Defective Bilayer Graphene and Formate Decomposition, we compute energy MAE in meV/atom by dividing each configuration's predicted and reference total energies by its atom count before computing the error. For Zeolite, we compute energy MAE from total energies per configuration and report it in meV. We compute force MAE by averaging absolute errors over all atoms and their three Cartesian components. Appendix~\ref{app:experiments} provides dataset splits, training hyperparameters, and evaluation details.

Table~\ref{tab:dataset_comparison} shows that SpeedForce achieves accuracy comparable to or better than the strongest baselines across all three datasets. On Defective Bilayer Graphene, it achieves the lowest energy error (1.1~meV/atom) and force accuracy comparable to the best baseline (30.8 versus 28.3~meV/\AA). On Formate Decomposition, it matches the best energy result and achieves the lowest force error (34.8~meV/\AA). On Zeolite, it achieves the lowest energy error (15.7~meV) while matching the best force result (15.9~meV/\AA). SpeedForce achieves these results with only 0.94M parameters, fewer than any compared baseline, including the local-frame model AlphaNet \cite{alphanet} and the spherical harmonic models NequIP, MACE, and GrACE \cite{batzner2022nequip, batatia2022mace, GrACE}. This demonstrates that its scalar-vector formulation can capture complex atomic environments without explicit local frames or higher-order spherical harmonic features. 

\subsection{Inference Speed and Memory Scaling}
\label{sec:inf_mem_results}

We benchmark energy-and-force inference speed and peak memory usage on a single NVIDIA H100 GPU with 80~GB of memory, comparing SpeedForce with NequIP, MACE, MatterSim, GrACE, and AlphaNet \cite{batzner2022nequip, batatia2022mace, yang2024mattersimdeeplearningatomistic, GrACE, alphanet}. Both AlphaNet and SpeedForce use fused implementations. To examine scaling with system size, we construct progressively larger atomic configurations by periodically replicating a zeolite unit cell, preserving its composition and density as the atom count increases. We evaluate each model with its Atomic Simulation Environment (ASE) calculator\footnote{Documentation for the ASE calculator is available at \url{https://ase-lib.org/}}. To isolate model performance, we cache and reuse each model's graph construction across all steps to measure only inference speed and ensure results are invariant to the graph construction technique. At each system size, we perform five warm-up evaluations followed by twenty timed evaluations and report their mean latency. Appendix~\ref{app:experiments} provides baseline configurations.
\begin{figure*}[t]
\centering
\begin{subfigure}[t]{.41\textwidth}
\vspace{0pt}\centering
\begingroup
\pgfplotsset{every axis/.append style={
  font=\scriptsize, title style={font=\small},
  tick align=outside, tick pos=left, axis on top=false,
  major grid style={black!16}, minor grid style={black!7},
  grid=both, minor x tick num=8, minor y tick num=4,
  scaled ticks=false,
  legend style={draw=black!20,fill=white,font=\scriptsize,cells={anchor=west}}}}
\definecolor{AlphaNet}{HTML}{393b79}
\definecolor{GrACE}{HTML}{2ca02c}
\definecolor{MACE}{HTML}{d62728}
\definecolor{MatterSim}{HTML}{9467bd}
\definecolor{NequIP}{HTML}{8c564b}
\definecolor{SpeedForce}{HTML}{ff7f0e}
\begin{tikzpicture}[baseline=(main.north west)]
\begin{axis}[name=main,scale only axis,width=.80\linewidth,height=.576\linewidth,xmode=log,
  xmin=7906.0704182456,xmax=1150267.8636829,
  ymin=13.5,ymax=24.9,
  ytick distance=2,minor y tick num=1,
  xlabel={Maximum throughput (atoms/s)},
  ylabel={Test force MAE (meV/\AA)},clip=false]
\addplot[only marks,mark=*,mark size=3.805355bp,mark options={fill=AlphaNet,draw=white,fill opacity=0.62,line width=.5bp}] coordinates {(114165.72372415,15.9)};
\node[anchor=west,xshift=5.591069bp,yshift=0bp,text=AlphaNet,font=\scriptsize,align=left,inner sep=0pt] at (axis cs:114165.72372415,15.9) {AlphaNet\\2.2M};
\addplot[only marks,mark=*,mark size=10bp,mark options={fill=GrACE,draw=white,fill opacity=0.62,line width=.5bp}] coordinates {(80723.111774036,23.4)};
\node[anchor=west,xshift=11.78571bp,yshift=0bp,text=GrACE,font=\scriptsize,align=left,inner sep=0pt] at (axis cs:80723.111774036,23.4) {GrACE\\15M};
\addplot[only marks,mark=*,mark size=7.071068bp,mark options={fill=MACE,draw=white,fill opacity=0.62,line width=.5bp}] coordinates {(28284.182253945,18.3)};
\node[anchor=west,xshift=8.856782bp,yshift=0bp,text=MACE,font=\scriptsize,align=left,inner sep=0pt] at (axis cs:28284.182253945,18.3) {MACE\\7.5M};
\addplot[only marks,mark=*,mark size=5.477226bp,mark options={fill=MatterSim,draw=white,fill opacity=0.62,line width=.5bp}] coordinates {(38134.88474527,22.1)};
\node[anchor=east,xshift=-7.26294bp,yshift=0bp,text=MatterSim,font=\scriptsize,align=left,inner sep=0pt] at (axis cs:38134.88474527,22.1) {MatterSim\\4.5M};
\addplot[only marks,mark=*,mark size=5.354126bp,mark options={fill=NequIP,draw=white,fill opacity=0.62,line width=.5bp}] coordinates {(12649.712669193,17.1)};
\node[anchor=west,xshift=7.13984bp,yshift=0bp,text=NequIP,font=\scriptsize,align=left,inner sep=0pt] at (axis cs:12649.712669193,17.1) {NequIP\\4.3M};
\addplot[only marks,mark=*,mark size=2.500667bp,mark options={fill=SpeedForce,draw=white,fill opacity=0.62,line width=.5bp}] coordinates {(1027024.8782883,15.9)};
\node[anchor=east,xshift=-4.286381bp,yshift=-13bp,text=SpeedForce,font=\scriptsize,align=left,inner sep=0pt] at (axis cs:1027024.8782883,15.9) {SpeedForce\\0.938M};
\end{axis}
\end{tikzpicture}
\endgroup\par
\caption{Force prediction accuracy.}
\label{fig:speed-accuracy-force}
\end{subfigure}\hfill
\begin{subfigure}[t]{.41\textwidth}
\vspace{0pt}\centering
\begingroup
\pgfplotsset{every axis/.append style={
  font=\scriptsize, title style={font=\small},
  tick align=outside, tick pos=left, axis on top=false,
  major grid style={black!16}, minor grid style={black!7},
  grid=both, minor x tick num=8, minor y tick num=4,
  scaled ticks=false,
  legend style={draw=black!20,fill=white,font=\scriptsize,cells={anchor=west}}}}
\definecolor{AlphaNet}{HTML}{393b79}
\definecolor{GrACE}{HTML}{2ca02c}
\definecolor{MACE}{HTML}{d62728}
\definecolor{MatterSim}{HTML}{9467bd}
\definecolor{NequIP}{HTML}{8c564b}
\definecolor{SpeedForce}{HTML}{ff7f0e}
\begin{tikzpicture}[baseline=(main.north west)]
\begin{axis}[name=main,scale only axis,width=.80\linewidth,height=.576\linewidth,xmode=log,
  xmin=7906.0704182456,xmax=1150267.8636829,
  ymin=14.7,ymax=27.6,
  ytick distance=5,minor y tick num=4,
  xlabel={Maximum throughput (atoms/s)},
  ylabel={Energy MAE (meV/structure)},clip=false]
\addplot[only marks,mark=*,mark size=3.805355bp,mark options={fill=AlphaNet,draw=white,fill opacity=0.62,line width=.5bp}] coordinates {(114165.72372415,17.1)};
\node[anchor=west,xshift=5.591069bp,yshift=0bp,text=AlphaNet,font=\scriptsize,align=left,inner sep=0pt] at (axis cs:114165.72372415,17.1) {AlphaNet\\2.2M};
\addplot[only marks,mark=*,mark size=10bp,mark options={fill=GrACE,draw=white,fill opacity=0.62,line width=.5bp}] coordinates {(80723.111774036,25.6)};
\node[anchor=west,xshift=11.78571bp,yshift=0bp,text=GrACE,font=\scriptsize,align=left,inner sep=0pt] at (axis cs:80723.111774036,25.6) {GrACE\\15M};
\addplot[only marks,mark=*,mark size=7.071068bp,mark options={fill=MACE,draw=white,fill opacity=0.62,line width=.5bp}] coordinates {(28284.182253945,20.9)};
\node[anchor=west,xshift=8.856782bp,yshift=0bp,text=MACE,font=\scriptsize,align=left,inner sep=0pt] at (axis cs:28284.182253945,20.9) {MACE\\7.5M};
\addplot[only marks,mark=*,mark size=5.477226bp,mark options={fill=MatterSim,draw=white,fill opacity=0.62,line width=.5bp}] coordinates {(38134.88474527,24.4)};
\node[anchor=east,xshift=-7.26294bp,yshift=0bp,text=MatterSim,font=\scriptsize,align=left,inner sep=0pt] at (axis cs:38134.88474527,24.4) {MatterSim\\4.5M};
\addplot[only marks,mark=*,mark size=5.354126bp,mark options={fill=NequIP,draw=white,fill opacity=0.62,line width=.5bp}] coordinates {(12649.712669193,19.2)};
\node[anchor=west,xshift=7.13984bp,yshift=0bp,text=NequIP,font=\scriptsize,align=left,inner sep=0pt] at (axis cs:12649.712669193,19.2) {NequIP\\4.3M};
\addplot[only marks,mark=*,mark size=2.500667bp,mark options={fill=SpeedForce,draw=white,fill opacity=0.62,line width=.5bp}] coordinates {(1027024.8782883,15.7)};
\node[anchor=east,xshift=-4.286381bp,yshift=0bp,text=SpeedForce,font=\scriptsize,align=left,inner sep=0pt] at (axis cs:1027024.8782883,15.7) {SpeedForce\\0.938M};
\end{axis}
\end{tikzpicture}
\endgroup\par
\caption{Energy prediction accuracy.}
\label{fig:speed-accuracy-energy}
\end{subfigure}\hfill
\begin{minipage}[t]{.14\textwidth}
\vspace{0pt}\centering
\begingroup
\pgfmathsetlengthmacro{\legendheight}{.576*.41/.14*\linewidth}
\pgfmathsetlengthmacro{\legendwidth}{\linewidth-2pt}
\pgfmathsetlengthmacro{\legendcenter}{.5*\legendwidth}
\pgfmathsetlengthmacro{\legendcirclex}{.28*\legendwidth}
\pgfmathsetlengthmacro{\legendlabelx}{.54*\legendwidth}
\begin{tikzpicture}[baseline=(legendtop)]
\coordinate (legendtop) at (0,0);
\draw[draw=black!35,line width=.5pt] (0,0) rectangle (\legendwidth,-\legendheight);
\node[anchor=north,font=\scriptsize,align=center,inner sep=0pt] at (\legendcenter,-5pt) {Parameters (M)};
\pgfmathsetlengthmacro{\legendy}{-0.22*\legendheight}
\filldraw[fill=black!45,draw=white] (\legendcirclex,\legendy) circle[radius=2.581989bp];
\node[anchor=west,font=\scriptsize,inner sep=0pt] at (\legendlabelx,\legendy) {1M};
\pgfmathsetlengthmacro{\legendy}{-0.44*\legendheight}
\filldraw[fill=black!45,draw=white] (\legendcirclex,\legendy) circle[radius=5.773503bp];
\node[anchor=west,font=\scriptsize,inner sep=0pt] at (\legendlabelx,\legendy) {5M};
\pgfmathsetlengthmacro{\legendy}{-0.66*\legendheight}
\filldraw[fill=black!45,draw=white] (\legendcirclex,\legendy) circle[radius=8.164966bp];
\node[anchor=west,font=\scriptsize,inner sep=0pt] at (\legendlabelx,\legendy) {10M};
\pgfmathsetlengthmacro{\legendy}{-0.88*\legendheight}
\filldraw[fill=black!45,draw=white] (\legendcirclex,\legendy) circle[radius=10bp];
\node[anchor=west,font=\scriptsize,inner sep=0pt] at (\legendlabelx,\legendy) {15M};
\end{tikzpicture}
\endgroup\par
\end{minipage}
\caption{Zeolite reference test errors versus maximum measured energy-and-force inference throughput using an NVIDIA H100 GPU with cached GPU input graphs.}
\label{fig:speed-accuracy}
\end{figure*}

\subsubsection{Inference Speed}
SpeedForce achieves the lowest energy-and-force inference latency at every matched system size, reducing the time spent on inference over a molecular dynamics trajectory. As shown in Figure~\ref{fig:inference-scaling}, SpeedForce's latency remains near 5--6~ms as the system grows from 1,176 to 2,646 atoms. Over the same range, baseline latencies increase by factors of 1.7 to 2.1. This nearly constant latency is consistent with fixed kernel launch costs and the GPU's ability to process additional atoms in parallel. The latency gap generally widens as system size increases. SpeedForce achieves its largest matched-size speedup of $72.7\times$ over NequIP at 16,464 atoms. At 47,040 atoms, the largest system size reached by any baseline, SpeedForce takes 48~ms per evaluation compared with 412~ms for AlphaNet, the fastest baseline at that size, yielding an $8.6\times$ speedup.

These savings add up over a molecular dynamics trajectory, where energies and forces are evaluated repeatedly. At 47,040 atoms, the measured latencies correspond to approximately 1.3~hours of inference with SpeedForce and 11.5~hours with AlphaNet over 100,000 steps, assuming one evaluation per step. These estimates extrapolate the measured inference cost and exclude graph updates and other simulation overheads. Reducing this repeated inference cost leaves more of a fixed GPU budget available for longer trajectories or additional independent runs, helping researchers examine differences that shorter simulations may leave unresolved \cite{gonnheimer2026molecular}.

\begin{figure*}[t]
\centering
\begingroup
\definecolor{MpFCMemorySFUnfusedColor}{HTML}{86BBDD}
\definecolor{MpFCMemorySFFusedColor}{HTML}{0072B2}
\definecolor{MpFCMemoryANUnfusedColor}{HTML}{F2BF86}
\definecolor{MpFCMemoryANFusedColor}{HTML}{D55E00}

\pgfplotstableread[col sep=space]{
atoms ANUnfused ANFused SFUnfused SFFused
16 13.8388671875 11.72119140625 12.90087890625 9.9658203125
32 23.349609375 14.408203125 22.33984375 10.15673828125
64 62.08203125 25.6630859375 60.66552734375 10.673828125
128 214.56201171875 68.18896484375 213.85546875 12.24658203125
256 825.7607421875 240.2373046875 824.76708984375 17.548828125
512 3269.259765625 921.767578125 3267.24658203125 36.8095703125
1024 13031.35546875 3648.99609375 13025.20947265625 110.7099609375
}\mpFCMemoryForwardData
\pgfplotstableread[col sep=space]{
atoms ANUnfused ANFused SFUnfused SFFused
16 21.99853515625 20.83984375 13.06494140625 10.1083984375
32 31.47705078125 26.61083984375 22.91796875 10.47900390625
64 69.82275390625 51.09765625 63.13427734375 11.46630859375
128 221.78173828125 139.7978515625 222.16796875 14.4248046875
256 827.6005859375 499.79296875 857.51708984375 24.2802734375
512 3245.216796875 1937.751953125 3396.77783203125 59.8037109375
1024 12906.45703125 7679.408203125 13538.70947265625 195.7021484375
}\mpFCMemoryBackwardData

\pgfplotsset{
  mpfc memory/.style={
    ybar=0pt,
    bar width=4pt,
    width=\linewidth,
    height=6.2cm,
    ymin=1,
    ymax=20000,
    ytick={1,10,100,1000,10000},
    yticklabels={$1$,$10$,$100$,$1\,000$,$10\,000$},
    /pgfplots/minor ytick={
      2,3,4,5,6,7,8,9,
      20,30,40,50,60,70,80,90,
      200,300,400,500,600,700,800,900,
      2000,3000,4000,5000,6000,7000,8000,9000,
      20000
    },
    /pgfplots/major tick length=3pt,
    /pgfplots/minor tick length=1.8pt,
    xlabel={Number of atoms},
    ylabel={Peak allocated memory (MiB)},
    scaled y ticks=false,
    yticklabel style={/pgf/number format/fixed},
    tick label style={font=\footnotesize},
    label style={font=\small},
    ymajorgrids=true,
    /pgfplots/yminorgrids=true,
    /pgfplots/major grid style={draw=gray!35,line width=0.3pt},
    /pgfplots/minor grid style={draw=gray!15,line width=0.15pt},
    axis line style={gray!60},
    tick align=outside,
    legend style={
      draw=none,
      font=\small,
      /tikz/every even column/.append style={column sep=1em}
    },
    legend columns=2,
  },
  mpfc memory an unfused/.style={fill=MpFCMemoryANUnfusedColor,draw=MpFCMemoryANFusedColor},
  mpfc memory an fused/.style={fill=MpFCMemoryANFusedColor,draw=MpFCMemoryANFusedColor},
  mpfc memory sf unfused/.style={fill=MpFCMemorySFUnfusedColor,draw=MpFCMemorySFFusedColor},
  mpfc memory sf fused/.style={fill=MpFCMemorySFFusedColor,draw=MpFCMemorySFFusedColor},
}

\pgfplotslegendfromname{mpFullyConnectedMemorySemilogLegend}
\par\medskip

\begin{subfigure}[t]{0.48\linewidth}
\centering
\resizebox{\linewidth}{!}{%
\begin{tikzpicture}
\begin{semilogyaxis}[
  mpfc memory,
  /pgfplots/log basis y=10,
  /pgfplots/log origin y=0, 
  xmin=-0.6, xmax=6.6,
  xtick={0,1,2,3,4,5,6},
  xticklabels={16,32,64,128,256,512,1024},
  legend to name=mpFullyConnectedMemorySemilogLegend,
]
\addplot+[mpfc memory an unfused] table[x expr=\coordindex,y=ANUnfused] {\mpFCMemoryForwardData};
\addlegendentry{AlphaNet unfused}
\addplot+[mpfc memory an fused] table[x expr=\coordindex,y=ANFused] {\mpFCMemoryForwardData};
\addlegendentry{AlphaNet fused}
\addplot+[mpfc memory sf unfused] table[x expr=\coordindex,y=SFUnfused] {\mpFCMemoryForwardData};
\addlegendentry{SpeedForce unfused}
\addplot+[mpfc memory sf fused] table[x expr=\coordindex,y=SFFused] {\mpFCMemoryForwardData};
\addlegendentry{SpeedForce fused}
\end{semilogyaxis}
\end{tikzpicture}%
}
\caption{Forward pass.}
\label{fig:fully-connected-message-passing-memory-log-forward}
\end{subfigure}\hfill
\begin{subfigure}[t]{0.48\linewidth}
\centering
\resizebox{\linewidth}{!}{%
\begin{tikzpicture}
\begin{semilogyaxis}[
  mpfc memory,
  /pgfplots/log basis y=10,
  /pgfplots/log origin y=0,
  xmin=-0.6, xmax=6.6,
  xtick={0,1,2,3,4,5,6},
  xticklabels={16,32,64,128,256,512,1024},
]
\addplot+[mpfc memory an unfused] table[x expr=\coordindex,y=ANUnfused] {\mpFCMemoryBackwardData};
\addplot+[mpfc memory an fused] table[x expr=\coordindex,y=ANFused] {\mpFCMemoryBackwardData};
\addplot+[mpfc memory sf unfused] table[x expr=\coordindex,y=SFUnfused] {\mpFCMemoryBackwardData};
\addplot+[mpfc memory sf fused] table[x expr=\coordindex,y=SFFused] {\mpFCMemoryBackwardData};
\end{semilogyaxis}
\end{tikzpicture}%
}
\caption{Backward pass (input gradients only).}
\label{fig:fully-connected-message-passing-memory-log-backward}
\end{subfigure}

\caption{Peak allocated GPU memory for fused and unfused message passing on
fully connected graphs using an NVIDIA RTX 5090.}
\label{fig:fully-connected-message-passing-memory-log}
\endgroup
\end{figure*}

\begin{figure*}[t]
\centering
\begingroup
\definecolor{MpFCSFUnfusedColor}{HTML}{86BBDD}
\definecolor{MpFCSFFusedColor}{HTML}{0072B2}
\definecolor{MpFCANUnfusedColor}{HTML}{F2BF86}
\definecolor{MpFCANFusedColor}{HTML}{D55E00}

\pgfplotstableread[col sep=space]{
atoms SFUnfused SFFused ANUnfused ANFused
16 245579.57942504322 881834.1995358581 66529.17245103113 120729.2047772362
32 489715.9769372234 1356852.0590347291 135584.02944976994 241283.62834016047
64 753863.5663301431 1958863.9077488936 278086.7612050151 427624.54657265026
128 479501.3344640496 2433830.240677256 357206.6424141331 570816.9880017542
256 176963.73958584154 2790373.2662664126 171882.21972349682 317045.1328071205
512 85520.10870833506 3085229.518939377 87048.0635032923 147062.20535546078
1024 42622.622755973774 1647446.4729489484 40961.023463072524 66850.50351653447
}\mpFCForwardData

\pgfplotstableread[col sep=space]{
atoms SFUnfused SFFused ANUnfused ANFused
16 106678.04415506173 274574.4077698181 47895.01528972189 91499.67892848395
32 216379.96712309332 512295.0918535991 96674.39998728705 183469.40841109626
64 425170.07140238787 615668.7817212496 199342.1749107003 297287.24849835056
128 312500.0078944142 984251.917243377 245098.04715573962 395569.63206770655
256 115687.18593181392 932835.8090050292 105496.35778113164 163185.37604731994
512 54794.521353262244 714285.7397545367 48474.41881042983 73953.55688151438
1024 27283.64165332479 358422.93176501733 23518.89775072858 37096.11648466197
}\mpFCBackwardData

\pgfplotsset{
  mpfc throughput/.style={
    ybar=0pt,
    bar width=4pt,
    width=\linewidth,
    height=6.2cm,
    ymin=0,
    xmin=-0.6, xmax=6.6,
    xtick={0,1,2,3,4,5,6},
    xticklabels={16,32,64,128,256,512,1024},
    xlabel={Number of atoms},
    ylabel={Throughput ($10^6$ atoms/s)},
    scaled y ticks=false,
    yticklabel style={/pgf/number format/fixed},
    tick label style={font=\footnotesize},
    label style={font=\small},
    title style={font=\small},
    ymajorgrids=true,
    grid style={gray!20},
    axis line style={gray!60},
    tick align=outside,
    legend style={
      draw=none,
      font=\small,
      /tikz/every even column/.append style={column sep=1em}
    },
    legend columns=2,
  },
  mpfc sf unfused/.style={fill=MpFCSFUnfusedColor,draw=MpFCSFFusedColor},
  mpfc sf fused/.style={fill=MpFCSFFusedColor,draw=MpFCSFFusedColor},
  mpfc an unfused/.style={fill=MpFCANUnfusedColor,draw=MpFCANFusedColor},
  mpfc an fused/.style={fill=MpFCANFusedColor,draw=MpFCANFusedColor},
}

\pgfplotslegendfromname{mpFullyConnectedLegend}
\par\medskip

\begin{subfigure}[t]{0.48\linewidth}
\centering
\resizebox{\linewidth}{!}{%
\begin{tikzpicture}
\begin{axis}[
  mpfc throughput,
  ymax=3.4,
  ytick={0,1,2,3},
  legend to name=mpFullyConnectedLegend,
]
\addplot+[mpfc an unfused] table[x expr=\coordindex,y expr=\thisrow{ANUnfused}/1000000] {\mpFCForwardData};
\addlegendentry{AlphaNet unfused}
\addplot+[mpfc an fused] table[x expr=\coordindex,y expr=\thisrow{ANFused}/1000000] {\mpFCForwardData};
\addlegendentry{AlphaNet fused}
\addplot+[mpfc sf unfused] table[x expr=\coordindex,y expr=\thisrow{SFUnfused}/1000000] {\mpFCForwardData};
\addlegendentry{SpeedForce unfused}
\addplot+[mpfc sf fused] table[x expr=\coordindex,y expr=\thisrow{SFFused}/1000000] {\mpFCForwardData};
\addlegendentry{SpeedForce fused}
\end{axis}
\end{tikzpicture}%
}
\caption{Forward pass.}
\label{fig:fully-connected-message-passing-forward}
\end{subfigure}\hfill
\begin{subfigure}[t]{0.48\linewidth}
\centering
\resizebox{\linewidth}{!}{%
\begin{tikzpicture}
\begin{axis}[
  mpfc throughput,
  ymax=1.1,
  ytick={0,0.25,0.5,0.75,1},
]
\addplot+[mpfc an unfused] table[x expr=\coordindex,y expr=\thisrow{ANUnfused}/1000000] {\mpFCBackwardData};
\addplot+[mpfc an fused] table[x expr=\coordindex,y expr=\thisrow{ANFused}/1000000] {\mpFCBackwardData};
\addplot+[mpfc sf unfused] table[x expr=\coordindex,y expr=\thisrow{SFUnfused}/1000000] {\mpFCBackwardData};
\addplot+[mpfc sf fused] table[x expr=\coordindex,y expr=\thisrow{SFFused}/1000000] {\mpFCBackwardData};
\end{axis}
\end{tikzpicture}%
}
\caption{Backward pass (input gradients only).}
\label{fig:fully-connected-message-passing-backward}
\end{subfigure}

\caption{Fused and unfused message-passing throughput on fully connected
graphs using an NVIDIA RTX~5090.}
\label{fig:fully-connected-message-passing}
\endgroup
\end{figure*}

\subsubsection{GPU Memory and Maximum System Size}
SpeedForce reduces peak GPU memory use at matched system sizes, allowing it to evaluate substantially larger systems on a single H100. Its memory footprint remains small well beyond the latency plateau in Figure~\ref{fig:inference-scaling}. At 9,408 atoms, SpeedForce reserves just 2.03~GB, and MatterSim reserves 50.24~GB, yielding the largest relative memory gap of $24.7\times$ (Figure~\ref{fig:memory-scaling}). At 47,040 atoms, the largest system size reached by any baseline, SpeedForce reserves 10.61~GB. GrACE, the most memory-efficient baseline at that size, reserves 57.09~GB ($5.4\times$ as much). On the same H100, SpeedForce evaluates a 412,776-atom system in approximately 402~ms, handling $8.8\times$ as many atoms as the largest baseline run. At these system sizes, retaining forward activations to differentiate the energy contributes to peak GPU memory use. In Appendix~\ref{app:activation-checkpointing}, we evaluate activation checkpointing, which reduces this memory cost by recomputing selected activations during differentiation. With activation checkpointing, SpeedForce reaches 1,016,064 atoms on the same H100 at the 5~\AA{} cutoff.

GPU memory limits can prevent researchers from checking whether their findings depend on simulation size \cite{hu2025global}. These checks matter because a small system may not provide enough room for spatial patterns to develop, and increasing the atom count can reveal behavior absent from smaller configurations \cite{xie2026incongruent}. SpeedForce's lower memory footprint makes such comparisons more accessible and, in some cases, possible.

\subsection{A Free Lunch: Highest Throughput, Smallest Footprint, and Best Accuracy}

Figures~\ref{fig:speed-accuracy-force} and~\ref{fig:speed-accuracy-energy} show how peak energy-and-force inference throughput relates to Zeolite prediction accuracy. We use the same experimental setup as in Section \ref{sec:inf_mem_results}. For each model, we compute throughput as the atom count divided by mean inference latency and take the maximum over successfully evaluated system sizes. SpeedForce reaches approximately $1.03\times10^6$ atoms/s, or $9.0\times$ the peak throughput of AlphaNet, the highest-throughput baseline. With 0.94M parameters, the fewest among the models compared, SpeedForce matches the lowest force MAE (15.9~meV/\AA{}) and achieves the lowest energy MAE (15.7~meV per structure). This throughput margin motivates testing whether larger versions of SpeedForce could further reduce prediction errors while retaining a throughput advantage over the baselines. Taken together, our results demonstrate a practical free lunch: SpeedForce increases inference throughput and reduces GPU memory use while matching or improving on the best baseline in energy and force accuracy comparisons.

\subsection{Effect of Kernel Fusion}

To isolate kernel fusion, we benchmark the message-passing networks of SpeedForce and AlphaNet on fully connected directed graphs without self-loops, using synthetic features and $N=16, 32, 64, 128, 256, 512, 1024$ atoms ($E=N(N-1)$). Both architectures use 128 hidden channels and 16 heads; fused and unfused variants share weights and inputs within each architecture. We use float32 on an NVIDIA RTX 5090 
and report $N$ divided by median CUDA-event latency over 100 iterations after 25 warmup iterations. Forward passes are measured without autograd, and backward passes measure only the first-order derivative, with parameters frozen. We additionally measure peak PyTorch-allocated GPU memory separately after warmup, reporting the maximum of three runs. Peaks include live inputs and parameters and, for backward, retained forward activations; preparation and validation peaks, CUDA context memory, and non-PyTorch allocations are excluded.

\subsubsection{Memory Savings from Fusion}
Figures~\ref{fig:fully-connected-message-passing-memory-log-forward} and~\ref{fig:fully-connected-message-passing-memory-log-backward} show similar memory use for the two unfused architectures, but a growing separation between their fused implementations as graph size increases. At 1,024 atoms, fusion reduces SpeedForce's forward peak from 13,025 to 111~MiB and its backward peak from 13,539 to 196~MiB, reductions of $117.7\times$ and $69.2\times$, respectively. Fused AlphaNet still requires 3,649~MiB for the forward pass and 7,679~MiB for the backward pass, respectively $33.0\times$ and $39.2\times$ as much as fused SpeedForce.

The increasing savings with graph size are consistent with avoiding large intermediate tensors for each edge. In particular, SpeedForce retains a small backward footprint even when the measurement includes saved forward activations, reflecting its use of recomputation during differentiation. Memory use still increases because edge inputs and their gradients remain stored. Since these fully connected graphs contain $N(N-1)$ edges, they emphasize edge-storage costs rather than the fixed-density scaling examined in the full-model benchmarks. Avoiding intermediate storage also eliminates the global memory transfers needed to write and reload these tensors. We next quantify the resulting gains in message-passing throughput.

\subsubsection{Throughput Gains from Fusion}
Figures~\ref{fig:fully-connected-message-passing-forward} and~\ref{fig:fully-connected-message-passing-backward} show that fused SpeedForce achieves the highest forward and backward throughput at every tested atom count. At 1,024 atoms, fusion accelerates SpeedForce by $38.7\times$ in forward execution and $13.1\times$ in backward execution, compared with $1.63\times$ and $1.58\times$ for AlphaNet. Among fused implementations, SpeedForce is $24.6\times$ faster in the forward pass and $9.66\times$ faster in the backward pass. The larger fusion gains in SpeedForce support designing the message-passing formulation and its fused implementation together.

\section{Conclusion}
\label{sec:conclusion}

In this paper, we presented SpeedForce, a new NNIP designed to reduce GPU memory traffic during message passing. Current NNIPs create severe memory bottlenecks by writing large edge-level intermediate tensors to off-chip device memory and reading them back for neighborhood aggregation. SpeedForce addresses this by separating dense atomic state projections from pairwise geometric gating. This decoupled design lets edge scores, radial gates, and directional messages be evaluated and accumulated directly in on-chip registers. We derived and implemented custom fused forward, backward, and second-order backward kernels in Triton, avoiding storage of intermediate edge messages during forward and backward message passing during energy calculation, force evaluation, and force-matching training.

Across Defective Bilayer Graphene, Formate Decomposition, and Zeolite, SpeedForce matches or improves on the best baseline error in all energy and force comparisons using only 0.94M parameters. In periodic zeolite benchmarks, SpeedForce achieves up to $72.7\times$ faster energy-and-force inference at matched system sizes and reaches a peak throughput of $1.03\times10^6$ atoms/s, about $9.0\times$ that of AlphaNet, the fastest baseline. The message-passing ablation isolates the effect of kernel fusion. At 1,024 atoms, fusion increases forward and first-order backward throughput by $38.7\times$ and $13.1\times$, respectively, while reducing their peak allocated memory by factors of $117.7$ and $69.2$ relative to unfused SpeedForce. SpeedForce even evaluates a 412,776-atom system in approximately 402~ms, handling $8.8\times$ as many atoms as the next closest baseline. By reducing the intermediate memory bottleneck while preserving physical equivariance, SpeedForce enables faster molecular dynamics simulations and makes system sizes beyond the reach of the current NNIPs more accessible.

\section*{Acknowledgement}
This work was supported, in part, by the Department of Energy (DoE) grant DE-NA0004268.

\bibliography{example_paper}
\bibliographystyle{icml2026}

\newpage
\appendix
\onecolumn

\section{Model Details}
\label{app:model}

This appendix describes the node updates, radial features, initialization, and energy readout computed outside the fused message-passing kernels.

\subsection{Radial Basis and Envelope}
\label{app:bessel}

The interatomic distance is expanded using $K$ Bessel functions
\cite{gasteiger2020dimenet}:
\begin{equation}
\label{eq:app_bessel}
b_k(r_{ij}) = \frac{2}{r_c}\,
  \frac{\sin(\omega_k r_{ij}/r_c)}{r_{ij}},
  \qquad k=1,\ldots,K .
\end{equation}
The frequencies $\omega_k$ are trainable and initialized to $k\pi$. A two-layer MLP with dimensions $K \to C \to C$ and a hidden SiLU activation produces the radial features. These are multiplied by the cosine envelope of Equation \ref{eq:envelope} and projected to $H$ heads:
\begin{align}
\label{eq:app_rhid}
\mathbf{R}^{\text{hid}}_{ij}
  &= u(r_{ij})\,\mathrm{MLP}_r\big(\mathbf{b}(r_{ij})\big), \\
\mathbf{R}_{ij}
  &= \mathbf{W}_r\mathbf{R}^{\text{hid}}_{ij} .
\end{align}
The projection $\mathbf{W}_r \in \mathbb{R}^{H\times C}$ has no bias. Together with $u(r_c)=u'(r_c)=0$, this ensures that the radial gate and its first derivative vanish at the cutoff.

\subsection{Gated Equivariant Update Block}
\label{app:geu}

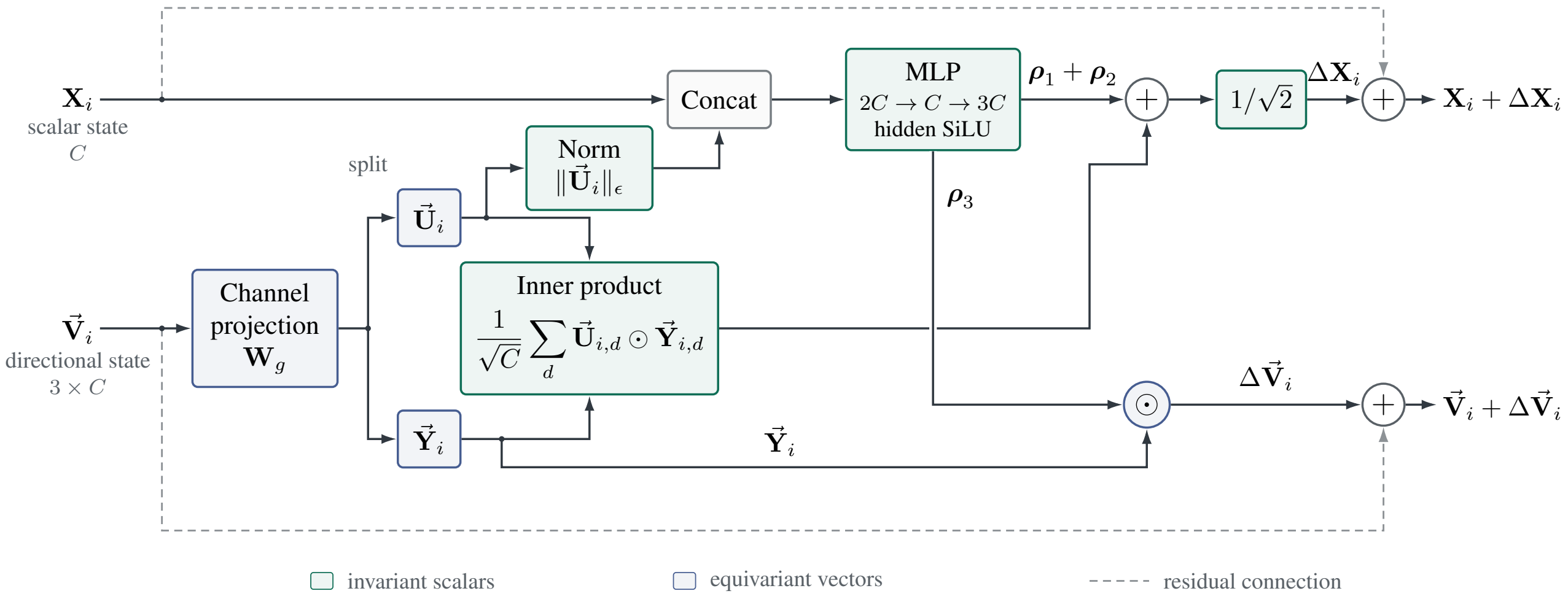
\begin{figure}[htbp]
\centering
\resizebox{\linewidth}{!}{%
\begingroup
\definecolor{geuteal}{HTML}{0F6E56}
\definecolor{geublue}{HTML}{465D91}
\definecolor{geuink}{HTML}{303840}
\begin{tikzpicture}[
  >={Latex[length=2.0mm,width=1.3mm]},
  font=\fontsize{10}{12}\selectfont,
  scalar/.style={draw=geuteal,fill=geuteal!7,line width=0.8pt,
    rounded corners=2pt,align=center,inner sep=5pt},
  vector/.style={draw=geublue,fill=geublue!7,line width=0.8pt,
    rounded corners=2pt,align=center,inner sep=5pt},
  neutral/.style={draw=geuink!65,fill=black!2,line width=0.8pt,
    rounded corners=2pt,align=center,inner sep=5pt},
  wire/.style={draw=geuink,line width=0.8pt,->},
  residual/.style={draw=geuink!55,line width=0.65pt,
    dash pattern=on 3pt off 2pt,->},
  add/.style={draw=geuink!80,fill=white,circle,line width=0.8pt,
    minimum size=5.5mm,inner sep=0pt,font=\large},
  gate/.style={draw=geublue,fill=geublue!7,circle,line width=0.8pt,
    minimum size=6mm,inner sep=0pt,font=\large},
  lab/.style={inner sep=2pt,align=center},
  tinylabel/.style={font=\fontsize{8.5}{10}\selectfont,
    text=geuink!80,inner sep=1pt,align=center}
]

\node[lab] (xin) at (0,4) {$\mathbf X_i$};
\node[tinylabel] at (0,3.48) {scalar state\\$C$};
\node[lab] (vin) at (0,1) {$\vec{\mathbf V}_i$};
\node[tinylabel] at (0,0.40) {directional state\\$3\times C$};
\node[lab,anchor=west] (xout) at (17.80,4)
  {$\mathbf X_i+\Delta\mathbf X_i$};
\node[lab,anchor=west] (vout) at (17.80,0)
  {$\vec{\mathbf V}_i+\Delta\vec{\mathbf V}_i$};

\node[vector,minimum width=1.90cm,minimum height=1.05cm]
  (proj) at (2.45,1) {Channel\\projection\\$\mathbf W_g$};
\node[vector,minimum width=0.82cm,minimum height=0.58cm]
  (u) at (4.60,2.45) {$\vec{\mathbf U}_i$};
\node[vector,minimum width=0.82cm,minimum height=0.58cm]
  (y) at (4.60,-0.45) {$\vec{\mathbf Y}_i$};

\node[scalar,minimum width=1.65cm,minimum height=0.85cm]
  (norm) at (6.70,3.10) {Norm\\$\|\vec{\mathbf U}_i\|_\epsilon$};
\node[scalar,minimum width=2.85cm,minimum height=1.10cm]
  (dot) at (6.70,1.00) {Inner product\\[3pt]
  $\displaystyle\frac{1}{\sqrt C}\sum_d
     \vec{\mathbf U}_{i,d}\odot\vec{\mathbf Y}_{i,d}$};
\node[neutral,minimum width=1.35cm,minimum height=0.75cm]
  (cat) at (8.40,4) {Concat};

\node[scalar,minimum width=1.95cm,minimum height=1.05cm]
  (mlp) at (11.20,4) {MLP\\[-1pt]
  {\fontsize{8.5}{10}\selectfont $2C\to C\to3C$}\\[-2pt]
  {\fontsize{8.5}{10}\selectfont hidden SiLU}};
\node[add] (sum) at (14,4) {$+$};
\node[scalar,minimum width=1.0cm,minimum height=0.72cm]
  (scale) at (15.5,4) {$1/\sqrt2$};
\node[gate] (mul) at (14,0) {$\odot$};
\node[add] (xadd) at (17.1,4) {$+$};
\node[add] (vadd) at (17.1,0) {$+$};

\draw[residual] (1.10,4) -- (1.10,5.20) -- (17.1,5.20) -- (xadd.north);
\draw[residual] (1.10,1) -- (1.10,-1.65) -- (17.1,-1.65) -- (vadd.south);

\draw[wire] (xin.east) -- (cat.west);
\draw[wire] (vin.east) -- (proj.west);
\draw[draw=geuink,line width=0.8pt] (proj.east) -- (3.8,1);
\draw[wire] (3.8,1) |- (u.west);
\draw[wire] (3.8,1) |- (y.west);
\node[tinylabel,anchor=south] at (3.80,2.95) {split};

\draw[wire] (u.east) -- (5.35,2.45) -- (5.35,3.10) -- (norm.west);
\draw[wire] (5.35,2.45) -- (6.70,2.45) -- (dot.north);
\draw[wire] (y.east) -- (6.70,-0.45) -- (dot.south);
\draw[wire] (norm.east) -| (cat.south);
\draw[wire] (cat.east) -- (mlp.west);

\draw[wire] (mlp.east) -- (sum.west)
  node[lab,midway,above=3pt] {$\boldsymbol\rho_1+\boldsymbol\rho_2$};
\draw[wire] (dot.east) -- (13.25,1) -- (13.25,3.15)
  -- (14,3.15) -- (sum.south);
\draw[wire] (sum.east) -- (scale.west);
\draw[wire] (scale.east) -- (xadd.west)
  node[lab,midway,above=3pt] {$\Delta\mathbf X_i$};
\draw[wire] (xadd.east) -- (xout.west);

\draw[wire,preaction={draw=white,line width=2.8pt,-}]
  (mlp.south) -- (11.20,0) -- (mul.west);
\node[lab,anchor=west] at (11.30,2.70) {$\boldsymbol\rho_3$};
\draw[wire] (5.55,-0.45) -- (5.55,-0.82) -- (14,-0.82) -- (mul.south);
\node[lab,above=2pt] at (9.2,-0.82) {$\vec{\mathbf Y}_i$};
\draw[wire] (mul.east) -- (vadd.west)
  node[lab,midway,above=3pt] {$\Delta\vec{\mathbf V}_i$};
\draw[wire] (vadd.east) -- (vout.west);

\foreach \p in {(1.10,4),(1.10,1),(3.8,1),(5.35,2.45),(5.55,-0.45)}
  \fill[geuink] \p circle (1.05pt);

\filldraw[draw=geuteal,fill=geuteal!7,rounded corners=1pt]
  (3.05,-2.42) rectangle (3.34,-2.20);
\node[tinylabel,anchor=west] at (3.49,-2.31) {invariant scalars};
\filldraw[draw=geublue,fill=geublue!7,rounded corners=1pt]
  (7.80,-2.42) rectangle (8.09,-2.20);
\node[tinylabel,anchor=west] at (8.24,-2.31) {equivariant vectors};
\draw[draw=geuink!55,line width=0.65pt,dash pattern=on 3pt off 2pt]
  (13.25,-2.31) -- (14.03,-2.31);
\node[tinylabel,anchor=west] at (14.18,-2.31) {residual connection};

\end{tikzpicture}
\endgroup

}
\caption{The gated equivariant update for atom $i$.
}
\label{fig:gated-update}
\end{figure}

Each SFMP block is followed by a node-level gated equivariant update \cite{schutt2021painn}. Let $\mathbf{X}_i$ and $\vec{\mathbf{V}}_i$ denote the scalar and directional states after the SFMP residual update. Figure \ref{fig:gated-update} summarizes the block and its residual connections.

A bias-free channel projection
$\mathbf{W}_g \in \mathbb{R}^{C \times 2C}$ produces two directional features:
\begin{equation}
[\,\vec{\mathbf{U}}_i \;\|\; \vec{\mathbf{Y}}_i\,]
  = \vec{\mathbf{V}}_i\mathbf{W}_g .
\end{equation}
The scalar state is concatenated with a smoothed channel-wise Euclidean
norm of $\vec{\mathbf{U}}_i$, defined as
\begin{equation}
\|\vec{\mathbf{U}}_i\|_{\epsilon}
  = \sqrt{\|\vec{\mathbf{U}}_i\|^{2}+\epsilon^{2}}-\epsilon,
  \qquad \epsilon=10^{-6}.
\end{equation}
The Euclidean norm is taken over the three Cartesian components, and the remaining operations are applied channel-wise. This smoothed norm provides well-defined second derivatives for force-matching training. The concatenated features are passed through a two-layer MLP with dimensions $2C \to C \to 3C$ and a hidden SiLU activation:
\begin{equation}
[\boldsymbol{\rho}_1,\boldsymbol{\rho}_2,\boldsymbol{\rho}_3]
  = \mathrm{MLP}_g\big(
      [\,\mathbf{X}_i \;\|\; \|\vec{\mathbf{U}}_i\|_{\epsilon}\,]
    \big).
\end{equation}

The three output vectors, each of width $C$, define the updates
\begin{align}
\label{eq:app_dx}
\Delta\mathbf{X}_i
  &= \frac{1}{\sqrt{2}}\left(
       \boldsymbol{\rho}_1 + \boldsymbol{\rho}_2
       + \frac{1}{\sqrt{C}}\sum_{d=1}^{3}
         \vec{\mathbf{U}}_{i,d} \odot \vec{\mathbf{Y}}_{i,d}
     \right), \\
\label{eq:app_dv}
\Delta\vec{\mathbf{V}}_i
  &= \boldsymbol{\rho}_3 \odot \vec{\mathbf{Y}}_i .
\end{align}
The norm supplied to the MLP and the Cartesian inner product in Equation \ref{eq:app_dx} provide two invariant paths from the directional state into the scalar update. In the directional update, \(\boldsymbol{\rho}_3\) applies the same invariant scale to all three Cartesian components of each channel of \(\vec{\mathbf{Y}}_i\), so the update rotates and reflects with the system. The dashed paths in Figure \ref{fig:gated-update} add these updates to the input states, yielding $\mathbf{X}_i + \Delta\mathbf{X}_i$ and $\vec{\mathbf{V}}_i + \Delta\vec{\mathbf{V}}_i$.

\subsection{Initial States and Energy Prediction}
\label{app:readout}

We use two learned embedding tables, \(\mathbf{T}\) and \(\mathbf{T}'\), both indexed by atomic number. To initialize atom \(i\), we look up its own embedding in \(\mathbf{T}\) and its neighbors’ embeddings in \(\mathbf{T}'\). We normalize these vectors using $\mathrm{LN}$ and initialize the atomic states as follows:
\begin{align}
\label{eq:app_init}
\mathbf{X}_i^{(0)}
  &= \mathrm{LN}(\mathbf{T}_{z_i})
     + \sum_{j\in\mathcal{N}(i)}
       \mathbf{R}^{\text{hid}}_{ij}\odot
       \mathrm{LN}(\mathbf{T}'_{z_j}), \\
\vec{\mathbf{V}}_i^{(0)} &= \mathbf{0} .
\end{align}
The scalar state combines information about the atom's element with information about its neighbors, weighted by distance. The directional state starts at zero. This initialization is performed once before the first layer.

After $L$ layers, the model predicts an energy contribution for each atom from its final scalar state using weights $\mathbf{w}_E$ and bias $\beta$. A learned multiplier $\lambda_{z_i}$ and offset $\mu_{z_i}$ adjust this contribution for each element. Summing over all atoms gives the total energy:
\begin{equation}
\mathcal{E} = \sum_{i=1}^{N}\left[
  \lambda_{z_i}\big(\mathbf{w}_E^\top\mathbf{X}_i^{(L)}+\beta\big)
  + \mu_{z_i}\right] .
\end{equation}
The force on each atom is the negative gradient of the total energy with respect to its position: $\mathbf{F}_i=-\nabla_{\mathbf{x}_i}\mathcal{E}$.

\section{Second-Order Backward Pass}
\label{app:doublebwd}

The second-order kernel computes the vector–Jacobian product of Algorithm \ref{alg:bwd}. We use $\mathbf{u}_Q,\mathbf{u}_K,\mathbf{u}_V,\mathbf{u}_{\vec{V}}, \mathbf{u}_R,\mathbf{u}_{\hat{e}}$ for the incoming gradients on its six outputs. The resulting gradients with respect to the forward inputs are denoted by $\mathbf{d}_Q,\mathbf{d}_K,\mathbf{d}_V,\mathbf{d}_{\vec{V}}, \mathbf{d}_R,\mathbf{d}_{\hat{e}}$, and the gradient with respect to the upstream gradient $\bar{\mathbf{G}}$ is denoted by $\mathbf{d}_G$.

\subsection{Gradient Expressions}

For each directed edge $(i,j)$, we reuse the score $s_{ij}$, gate $\mathbf{a}_{ij}$, and messages $\mathbf{m}^1_{ij},\mathbf{m}^2_{ij}$ from the main text. We also reuse $\mathbf{G}^{1:2}$, $\mathbf{G}_a$, $t$, and $\sigma'=\sigma(s_{ij})(1-\sigma(s_{ij}))$ from Equations \ref{eq:bwd1}--\ref{eq:bwd2}. Intermediate quantities below are local to this edge, and per-head scalars broadcast over their value channels.

The query and key gradients enter through a per-head scalar $p$, which combines with the radial gradient to form $\mathbf{b}$:

\begin{align}
\label{eq:app_p}
p &= \frac{\mathbf{u}_{Q,i}\cdot\mathbf{K}_j
           +\mathbf{Q}_i\cdot\mathbf{u}_{K,j}}{\sqrt{D_k}}, \\
\label{eq:app_b}
\mathbf{b} &= \sigma'\odot\mathbf{R}_{ij}\odot p
             +\sigma(s_{ij})\odot\mathbf{u}_{R,ij} .
\end{align}

Following the same head split as the forward messages, define

\begin{align}
\label{eq:app_n1}
\mathbf{n}^1 &= \mathbf{V}^{\text{lo}}_j\odot\mathbf{b}^{\text{lo}}
                +\mathbf{u}^{\text{lo}}_{V,j}\odot
                 \mathbf{a}^{\text{lo}}_{ij}, \\
\label{eq:app_n2}
\mathbf{n}^2 &= \mathbf{V}^{\text{hi}}_j\odot\mathbf{b}^{\text{hi}}
                +\mathbf{u}^{\text{hi}}_{V,j}\odot
                 \mathbf{a}^{\text{hi}}_{ij} .
\end{align}

The directional-state and edge-direction gradients contribute through

\begin{equation}
\label{eq:app_H}
\mathbf{H} = \left[
  \frac{1}{\sqrt{3C}}\sum_d
    \bar{\mathbf{G}}_{i,d}\odot\mathbf{u}_{\vec{V},j,d}
  \;\Big\|\;
  \frac{1}{\sqrt{C}}\sum_d
    \bar{\mathbf{G}}_{i,d}\,\mathbf{u}_{\hat{e},ij,d}
  \right],
\end{equation}

where $d$ indexes Cartesian components. The concatenated result is arranged across heads in the same way as $\mathbf{G}^{1:2}$. Combining it with the value gradient gives

\begin{equation}
\label{eq:app_Ha}
\mathbf{H}_a = \mathrm{rowsum}\big(
  \mathbf{H}\odot\mathbf{V}_j
  +\mathbf{G}^{1:2}\odot\mathbf{u}_{V,j}\big) .
\end{equation}
The second-order counterpart of $t$ is
\begin{equation}
\label{eq:app_t2}
t_2 = \frac{\sigma'}{\sqrt{D_k}}\odot\left[
  \mathbf{H}_a\odot\mathbf{R}_{ij}
  +\mathbf{G}_a\odot\mathbf{u}_{R,ij}
  +\mathbf{G}_a\odot\mathbf{R}_{ij}\odot
    \big(1-2\sigma(s_{ij})\big)\odot p\right] .
\end{equation}
The factor $1-2\sigma(s_{ij})$ arises from differentiating the sigmoid derivative.

The six forward-input gradients are then
\begin{align}
\label{eq:app_second_QK}
\mathbf{d}_{Q,i} &\mathrel{+}= t_2\,\mathbf{K}_j+t\,\mathbf{u}_{K,j}, &
\mathbf{d}_{K,j} &\mathrel{+}= t_2\,\mathbf{Q}_i+t\,\mathbf{u}_{Q,i}, \\
\label{eq:app_second_VR}
\mathbf{d}_{V,j} &\mathrel{+}= \mathbf{H}\odot\mathbf{a}_{ij}
                 +\mathbf{G}^{1:2}\odot\mathbf{b}, &
\mathbf{d}_{R,ij} &= \mathbf{H}_a\odot\sigma(s_{ij})
                   +\mathbf{G}_a\odot\sigma'\odot p, \\
\label{eq:app_second_geometry}
\mathbf{d}_{\vec{V},j} &\mathrel{+}=
  \frac{1}{\sqrt{3C}}\,\bar{\mathbf{G}}_i\odot\mathbf{n}^1, &
\mathbf{d}_{\hat{e},ij} &=
  \frac{1}{\sqrt{C}}\,\bar{\mathbf{G}}_i\mathbf{n}^2 .
\end{align}

Here the directional-state updates use channel-wise scaling, while the edge-direction gradient uses a matrix-vector product. The remaining output is

\begin{equation}
\label{eq:app_second_G}
\begin{aligned}
\mathbf{d}_{G,i} \mathrel{+}= \frac{1}{\sqrt{C}}\Big[
  &\frac{1}{\sqrt{3}}\big(
    \mathbf{u}_{\vec{V},j}\odot\mathbf{m}^1_{ij}
    +\vec{\mathbf{V}}_j\odot\mathbf{n}^1\big)+\mathbf{u}_{\hat{e},ij}\big(\mathbf{m}^2_{ij}\big)^\top
    +\hat{\mathbf{e}}_{ij}\big(\mathbf{n}^2\big)^\top\Big] .
\end{aligned}
\end{equation}
As in Equation \ref{eq:dvec}, the first terms scale directional features channel by channel, and the final terms are outer products with edge directions. Node-indexed gradients sum contributions from all edges that reference the node.

\subsection{Fused Execution}

Algorithm \ref{alg:dbwd} uses the same destination-centered CSR traversal as the first backward pass. All intermediates are computed and consumed within the edge loop. Destination-indexed outputs accumulate in registers, source-indexed outputs use atomic additions, and edge-indexed outputs are stored directly.

\begin{algorithm}[H]
  \small
  \caption{SpeedForce fused second-order backward pass.}
  \label{alg:dbwd}
  \begin{algorithmic}[1]
    \Require Forward inputs, CSR structure, $\bar{\mathbf{G}}$, and the six
             incoming gradients $\mathbf{u}_Q,\mathbf{u}_K,\mathbf{u}_V,
             \mathbf{u}_{\vec{V}},\mathbf{u}_R,\mathbf{u}_{\hat{e}}$.
    \State Initialize $\mathbf{d}_K,\mathbf{d}_V,\mathbf{d}_{\vec{V}}\gets 0$;
           allocate the remaining outputs.
    \For{each destination atom $i$ \textbf{in parallel}}
      \State Load $\mathbf{Q}_i,\mathbf{u}_{Q,i},\bar{\mathbf{G}}_i$ into registers
      \State Initialize register accumulators for $\mathbf{d}_{Q,i}$ and
             $\mathbf{d}_{G,i}$ to zero
      \For{$\mathbf{p}_i\leq e<\mathbf{p}_{i+1}$}
        \State $j\gets\mathbf{s}_e$
        \State Load source- and edge-indexed inputs and incoming gradients
        \State Recompute the forward and first-backward intermediates as in
               Algorithm \ref{alg:bwd}
        \State Compute $p,\mathbf{b},\mathbf{n}^1,\mathbf{n}^2,
               \mathbf{H},\mathbf{H}_a,t_2$ using
               Equations \ref{eq:app_p}--\ref{eq:app_t2}
        \State Compute the seven edge contributions using
               Equations \ref{eq:app_second_QK}--\ref{eq:app_second_G}
        \State Accumulate $\mathbf{d}_{Q,i}$ and $\mathbf{d}_{G,i}$ in registers
        \State \textbf{atomic add} to
               $\mathbf{d}_{K,j},\mathbf{d}_{V,j},\mathbf{d}_{\vec{V},j}$
        \State \textbf{store} $\mathbf{d}_{R,ij}$ and $\mathbf{d}_{\hat{e},ij}$
      \EndFor
      \State \textbf{store} $\mathbf{d}_{Q,i}$ and $\mathbf{d}_{G,i}$
    \EndFor
    \State \Return $\mathbf{d}_Q,\mathbf{d}_K,\mathbf{d}_V,
                   \mathbf{d}_{\vec{V}},\mathbf{d}_R,
                   \mathbf{d}_{\hat{e}},\mathbf{d}_G$
  \end{algorithmic}
\end{algorithm}

\section{Experimental Setup}
\label{app:experiments}
\subsection{Model and Training Hyperparameters}

All three models use the SpeedForce architecture with fused message passing, periodic boundary conditions, and all neighbors within a 5~\AA{} cutoff. Each model contains three message-passing layers with 128 hidden channels, 16 attention heads, and 32 radial basis functions. Smooth vector norms are enabled with $\epsilon=10^{-6}$ to support differentiation through the force calculation. Table \ref{tab:params} summarizes the model and training settings.

We optimize a weighted sum of energy and force mean absolute errors,
\begin{equation}
    \mathcal{L} = \lambda_E\mathcal{L}_E + \lambda_F\mathcal{L}_F,
    \qquad \lambda_E=1,\quad \lambda_F=100,
\end{equation}
where $\mathcal{L}_E$ is computed from total configuration energies and
$\mathcal{L}_F$ averages errors over atomic Cartesian force components.
Training uses AdamW \cite{loshchilov2017decoupled} with an initial learning rate of $10^{-3}$ and cosine annealing to a minimum learning rate of $10^{-8}$ over a maximum of 1,000 epochs. We use no learning-rate warmup or weight decay, clip the gradient norm at 0.5, and perform an optimizer update after each training batch. Validation is performed every 10 epochs.

\begin{table}[htbp]
    \centering
    \setlength{\tabcolsep}{7pt}
    \begin{tabular}{lccc}
    \toprule
    Parameter & D.G. & F.D. & Zeo. \\
    \midrule
    Message-passing layers & 3 & 3 & 3 \\
    Hidden channels & 128 & 128 & 128 \\
    Attention heads & 16 & 16 & 16 \\
    Radial basis functions & 32 & 32 & 32 \\
    Cutoff (\AA) & 5 & 5 & 5 \\
    \midrule
    Initial learning rate & $10^{-3}$ & $10^{-3}$ & $10^{-3}$ \\
    Minimum learning rate & $10^{-8}$ & $10^{-8}$ & $10^{-8}$ \\
    Maximum epochs & 1000 & 1000 & 1000 \\
    Training batch size & 32 & 16 & 128 \\
    Validation/test batch size & 32 & 32 & 128 \\
    Validation interval (epochs) & 10 & 10 & 10 \\
    Energy-loss weight $\lambda_E$ & 1 & 1 & 1 \\
    Force-loss weight $\lambda_F$ & 100 & 100 & 100 \\
    \bottomrule
    \end{tabular}
    \caption{SpeedForce model and training hyperparameters. D.G., F.D., and Zeo. denote
    Defective Bilayer Graphene, Formate Decomposition, and Zeolite, respectively.}
    \label{tab:params}
\end{table}

\subsection{Datasets}

The \textbf{Defective Bilayer Graphene} dataset \cite{Graphene} consists of single-point density functional theory (DFT) energy and atomic force calculations for two-layer graphene interfaces. These interfaces can contain defects consisting of single vacancies in one or both of the graphene layers. The intended application of this dataset is to simulate bonding between layers during superlubric sliding. Training on this dataset used the same training, validation, and testing splits defined by the dataset's authors.

The \textbf{Formate Decomposition on Copper} dataset \cite{batzner2022nequip} contains DFT force and energy structures simulating the dehydrogenation decomposition of formate on a copper surface. These structures consist of an initial, intermediate, and final state of decomposition, containing covalent and metallic bonds with potential charge transfer between atoms during the reaction. Following the sampling protocol described for AlphaNet \cite{alphanet}, we uniformly sampled 2,500 configurations for training and 250 for validation without replacement, using the remaining 4,105 configurations for testing.

The \textbf{Zeolite} dataset \cite{alphanet} is a collection of reference structures for 16 discrete zeolite formations; zeolites are microporous minerals mostly consisting of aluminum, silicon, and oxygen, with scientific applications in catalysis and sorption. Energies and atomic forces were calculated via Ab Initio Molecular Dynamics, resulting in 80,000 data points for each formation. SpeedForce was trained jointly across all 16 zeolite topologies using the supplied training, validation, and test splits, comprising 778,000, 266,000, and 244,000 configurations, respectively.

\subsection{Baselines}

We compare SpeedForce with NequIP, MACE, MatterSim, GrACE, and AlphaNet. Baseline energy and force errors are taken from \citet{alphanet}. For the inference-speed and memory benchmarks, we evaluate each baseline using the configurations described below.

\paragraph{NequIP.}
We evaluate NequIP \cite{batzner2022nequip} with two message-passing layers, 32 feature channels, and a cutoff radius of 5~\AA{}.

\paragraph{MACE.}
We evaluate MACE \cite{batatia2022mace} using the configuration described in its supplementary material: two message-passing layers, 256 feature channels, a maximum spherical harmonic degree of $l_{\max}=3$, eight Bessel radial basis functions, and a cutoff radius of 5~\AA{}. The multilayer perceptron (MLP) has layer widths of $[64,64,64,1024]$.

\paragraph{MatterSim.}
We use the pretrained 5M-parameter MatterSim model \cite{yang2024mattersimdeeplearningatomistic} provided in the authors' official repository.\footnote{MatterSim repository can be found at \url{https://github.com/microsoft/mattersim}}

\paragraph{GrACE.}
We use the pretrained two-layer GrACE model (GrACE-2L) \cite{GrACE} provided in the authors' official repository.\footnote{GrACE repository can be found at \url{https://github.com/ICAMS/grace-tensorpotential}}

\paragraph{AlphaNet.}
We evaluate AlphaNet \cite{alphanet} using the Zeolite configuration described in its supplementary material: three message-passing layers, 128 hidden channels, 32 radial basis functions, and a cutoff radius of 5~\AA{}. The complex-valued message transformation operates on 16 feature groups. We use its fused implementation for all inference-speed and memory comparisons.\footnote{AlphaNet repository can be found at \url{https://github.com/zmyybc/AlphaNet}}

\paragraph{Parameter counts.}
For Zeolite, parameter counts are measured directly from the models used in our inference benchmarks. We also measure AlphaNet's parameter counts directly for Formate Decomposition and Defective Bilayer Graphene. For the remaining baseline entries on these two datasets, we estimate parameter counts using the counts reported in the corresponding papers.

\subsection{System-Size Scaling Experimental Setup}

For this experiment, the first frame of the Zeolite dataset's BPH framework topology in the test split with 98 atoms was periodically repeated alongside other copies of the frame. The structure is expanded to create a cell with a maximum 1.75 cell-vector length ratio. The sizes of the supercells were decided by selecting increasingly large target atom counts with larger intervals as total atom count increases, and then selecting a supercell with repeats that approximate the requested target atom sizes. Each supercell has an average of 30.4 atoms in a 5~\AA radius with a maximum of 43 atoms in a 5~\AA range. Then, once per model, the ASE calculator is initialized and set to calculate only energy and force. The supercells are then provided to the ASE environment, and the model then performs one evaluation to capture graph construction output and record prediction results (to ensure agreement on results between evaluations), followed by 5 warm-up evaluations. Then, each model completes 20 timed evaluations, of which the average time for all 20 calls is reported. The same structure is evaluated repeatedly without any changes to the atomic structure, using the initial output of the graph constructor each time rather than recomputing the graph to account for differences in graph construction methods between models and to only measure the total inference latency for each model. 

\section{Activation Checkpointing Ablation}
\label{app:activation-checkpointing}

\begin{figure*}[t]
\centering
\begin{minipage}[t]{.48\textwidth}
\centering
\input{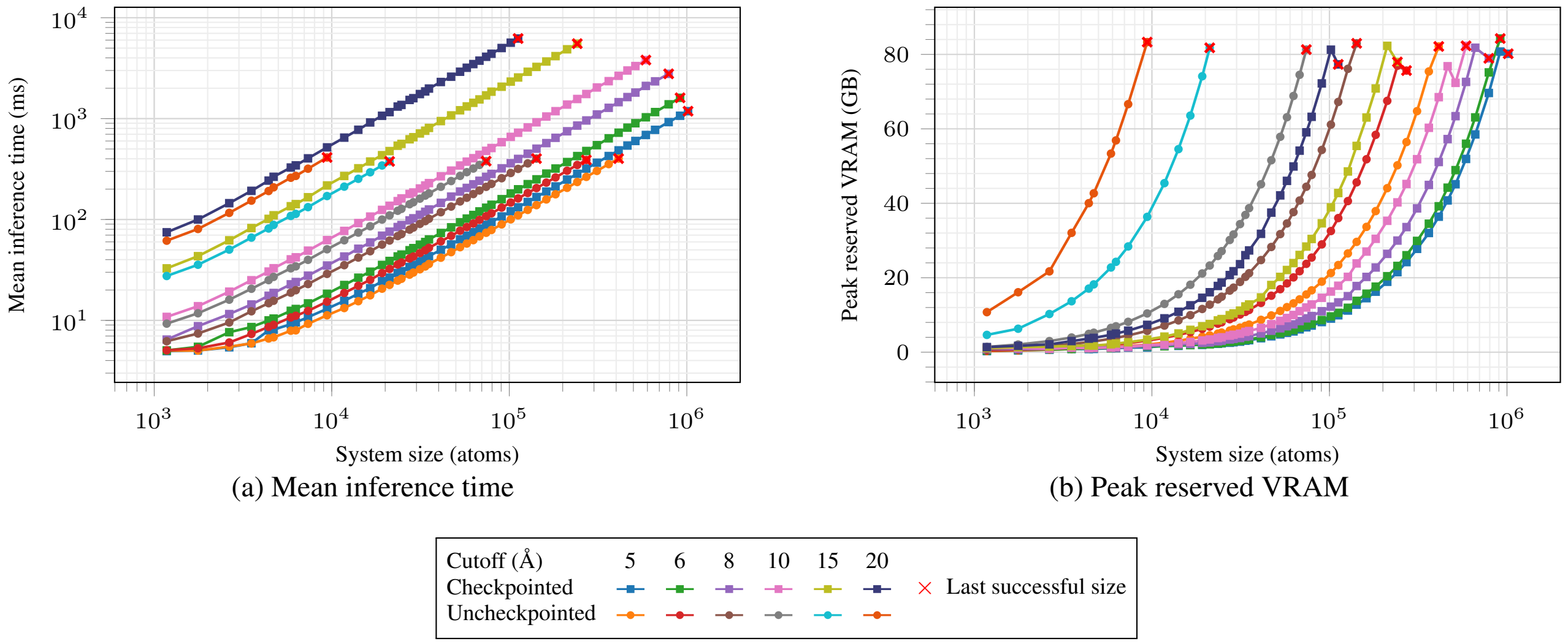}
\par{\small (a) Mean inference time\par}
\end{minipage}\hfill
\begin{minipage}[t]{.48\textwidth}
\centering
\providecommand{\SpeedForceAxisWidth}{.82\linewidth}
\providecommand{\SpeedForcePlotMarkSize}{.9pt}
\providecommand{\SpeedForcePlotLineWidth}{.8pt}
\providecommand{\SpeedForceEndpointMarkSize}{2pt}
\providecommand{\SpeedForceEndpointLineWidth}{.9pt}
\begingroup
\pgfplotsset{every axis/.append style={
  font=\scriptsize, title style={font=\small},
  tick align=outside, tick pos=left, axis on top=false,
  major grid style={black!16}, minor grid style={black!7},
  grid=both, minor x tick num=8, minor y tick num=4,
  scaled ticks=false,
  legend style={draw=black!20,fill=white,font=\scriptsize,cells={anchor=west}}}}
\definecolor{sf5c}{HTML}{1f77b4}
\definecolor{sf5u}{HTML}{ff7f0e}
\definecolor{sf6c}{HTML}{2ca02c}
\definecolor{sf6u}{HTML}{d62728}
\definecolor{sf8c}{HTML}{9467bd}
\definecolor{sf8u}{HTML}{8c564b}
\definecolor{sf10c}{HTML}{e377c2}
\definecolor{sf10u}{HTML}{7f7f7f}
\definecolor{sf15c}{HTML}{bcbd22}
\definecolor{sf15u}{HTML}{17becf}
\definecolor{sf20c}{HTML}{393b79}
\definecolor{sf20u}{HTML}{e6550d}
\begin{tikzpicture}[baseline=(main.north west)]
\begin{axis}[name=main,scale only axis,width=\SpeedForceAxisWidth,height=.492\linewidth,xmode=log,
  xlabel={System size (atoms)},ylabel={Peak reserved VRAM (GB)},
  xlabel style={inner sep=2pt}]
\addplot[color=sf5c,mark=square*,mark size=\SpeedForcePlotMarkSize,line width=\SpeedForcePlotLineWidth] coordinates {(1176,0.292) (1764,0.474) (2646,0.665) (3528,0.866) (4410,0.837) (4704,0.879) (5880,1.057) (6272,1.063) (7350,1.237) (9408,1.277) (11760,1.768) (14112,1.703) (16464,1.927) (19208,1.961) (21168,2.248) (23520,2.254) (24696,2.378) (27440,2.535) (28812,2.674) (31360,2.833) (33614,3.087) (35280,3.219) (41160,3.752) (47040,4.27) (52822,4.777) (57624,5.205) (62720,5.576) (67914,6.14) (74088,6.686) (79380,7.151) (90552,8.097) (101920,9.026) (112112,9.917) (127008,11.193) (142296,12.767) (161700,14.504) (182182,16.255) (211680,18.916) (241472,21.506) (271656,24.203) (311542,27.76) (363090,32.021) (412776,36.398) (463050,40.773) (513128,45.122) (588000,51.919) (662676,58.5) (790272,69.64) (916300,80.763) (1016064,80.17)};
\addplot[color=sf5u,mark=*,mark size=\SpeedForcePlotMarkSize,line width=\SpeedForcePlotLineWidth] coordinates {(1176,0.292) (1764,0.474) (2646,0.665) (3528,0.866) (4410,1.046) (4704,1.109) (5880,1.411) (6272,1.487) (7350,1.669) (9408,2.032) (11760,2.559) (14112,3.07) (16464,3.611) (19208,4.152) (21168,4.528) (23520,4.993) (24696,5.272) (27440,5.803) (28812,6.14) (31360,6.608) (33614,7.084) (35280,7.426) (41160,8.689) (47040,9.875) (52822,11.079) (57624,12.109) (62720,13.132) (67914,14.202) (74088,15.508) (79380,16.618) (90552,18.944) (101920,21.271) (112112,23.415) (127008,26.535) (142296,29.635) (161700,33.67) (182182,37.906) (211680,44.063) (241472,50.206) (271656,56.457) (311542,64.752) (363090,75.411) (412776,82.131)};
\addplot[color=sf6c,mark=square*,mark size=\SpeedForcePlotMarkSize,line width=\SpeedForcePlotLineWidth] coordinates {(1176,0.466) (1764,0.648) (2646,0.757) (3528,0.877) (4410,1.049) (4704,1.099) (5880,1.093) (6272,1.12) (7350,1.403) (9408,1.544) (11760,1.583) (14112,1.839) (16464,1.898) (19208,2.062) (21168,2.11) (23520,2.336) (24696,2.46) (27440,2.716) (28812,2.854) (31360,3.03) (33614,3.322) (35280,3.448) (41160,4.003) (47040,4.582) (52822,5.079) (57624,5.52) (62720,5.945) (67914,6.579) (74088,7.155) (79380,7.625) (90552,8.636) (101920,9.613) (112112,10.576) (127008,11.924) (142296,13.793) (161700,15.716) (182182,17.61) (211680,20.409) (241472,23.174) (271656,26.049) (311542,29.897) (363090,34.521) (412776,39.196) (463050,44.193) (513128,48.906) (588000,56.004) (662676,63.076) (790272,75.16) (916300,84.259)};
\addplot[color=sf6u,mark=*,mark size=\SpeedForcePlotMarkSize,line width=\SpeedForcePlotLineWidth] coordinates {(1176,0.466) (1764,0.648) (2646,0.902) (3528,1.187) (4410,1.46) (4704,1.567) (5880,1.965) (6272,2.08) (7350,2.445) (9408,3.108) (11760,3.859) (14112,4.662) (16464,5.383) (19208,6.25) (21168,6.87) (23520,7.653) (24696,8.024) (27440,8.86) (28812,9.32) (31360,10.104) (33614,10.819) (35280,11.346) (41160,13.241) (47040,15.171) (52822,16.928) (57624,18.486) (62720,20.091) (67914,21.752) (74088,23.733) (79380,25.411) (90552,28.955) (101920,32.548) (112112,36.027) (127008,40.595) (142296,45.626) (161700,51.833) (182182,58.389) (211680,67.518) (241472,76.953) (271656,75.655)};
\addplot[color=sf8c,mark=square*,mark size=\SpeedForcePlotMarkSize,line width=\SpeedForcePlotLineWidth] coordinates {(1176,0.784) (1764,0.833) (2646,0.86) (3528,1.38) (4410,1.242) (4704,1.239) (5880,1.434) (6272,1.174) (7350,1.342) (9408,1.686) (11760,1.841) (14112,2.101) (16464,2.2) (19208,2.508) (21168,2.638) (23520,2.93) (24696,3.085) (27440,3.408) (28812,3.582) (31360,3.798) (33614,4.157) (35280,4.322) (41160,5.039) (47040,5.767) (52822,6.419) (57624,6.967) (62720,7.483) (67914,8.353) (74088,9.097) (79380,9.716) (90552,10.997) (101920,12.233) (112112,13.38) (127008,15.049) (142296,17.775) (161700,20.223) (182182,22.75) (211680,26.42) (241472,29.985) (271656,33.607) (311542,38.63) (363090,44.931) (412776,51.091) (463050,57.25) (513128,63.403) (588000,72.612) (662676,81.791) (790272,78.937)};
\addplot[color=sf8u,mark=*,mark size=\SpeedForcePlotMarkSize,line width=\SpeedForcePlotLineWidth] coordinates {(1176,0.784) (1764,1.153) (2646,1.665) (3528,2.196) (4410,2.707) (4704,2.9) (5880,3.601) (6272,3.842) (7350,4.492) (9408,5.729) (11760,7.145) (14112,8.544) (16464,9.959) (19208,11.608) (21168,12.776) (23520,14.185) (24696,14.9) (27440,16.542) (28812,17.346) (31360,18.868) (33614,20.233) (35280,21.215) (41160,24.748) (47040,28.265) (52822,31.724) (57624,34.586) (62720,37.627) (67914,40.75) (74088,44.447) (79380,47.607) (90552,54.327) (101920,61.132) (112112,67.226) (127008,76.127) (142296,82.968)};
\addplot[color=sf10c,mark=square*,mark size=\SpeedForcePlotMarkSize,line width=\SpeedForcePlotLineWidth] coordinates {(1176,1.072) (1764,1.151) (2646,0.933) (3528,1.197) (4410,1.065) (4704,1.147) (5880,1.227) (6272,1.437) (7350,1.502) (9408,1.917) (11760,2.116) (14112,2.397) (16464,2.751) (19208,3.16) (21168,3.416) (23520,3.819) (24696,4.006) (27440,4.442) (28812,4.685) (31360,4.981) (33614,5.465) (35280,5.681) (41160,6.545) (47040,7.527) (52822,8.418) (57624,9.196) (62720,9.997) (67914,11.021) (74088,12.015) (79380,12.822) (90552,14.613) (101920,16.295) (112112,17.853) (127008,20.24) (142296,23.851) (161700,27.034) (182182,30.461) (211680,35.299) (241472,40.246) (271656,45.185) (311542,51.844) (363090,60.283) (412776,68.506) (463050,76.821) (513128,72.354) (588000,82.299)};
\addplot[color=sf10u,mark=*,mark size=\SpeedForcePlotMarkSize,line width=\SpeedForcePlotLineWidth] coordinates {(1176,1.405) (1764,2.062) (2646,2.982) (3528,3.947) (4410,4.918) (4704,5.241) (5880,6.526) (6272,6.952) (7350,8.156) (9408,10.408) (11760,12.973) (14112,15.561) (16464,18.128) (19208,21.154) (21168,23.283) (23520,25.847) (24696,27.137) (27440,30.14) (28812,31.631) (31360,34.41) (33614,36.874) (35280,38.695) (41160,45.12) (47040,51.556) (52822,57.865) (57624,63.122) (62720,68.831) (67914,74.516) (74088,81.292)};
\addplot[color=sf15c,mark=square*,mark size=\SpeedForcePlotMarkSize,line width=\SpeedForcePlotLineWidth] coordinates {(1176,1.12) (1764,1.365) (2646,1.495) (3528,1.665) (4410,1.825) (4704,1.783) (5880,2.129) (6272,2.343) (7350,2.665) (9408,3.387) (11760,4.184) (14112,5.029) (16464,6.004) (19208,6.973) (21168,7.577) (23520,8.535) (24696,8.9) (27440,9.945) (28812,10.427) (31360,11.165) (33614,12.285) (35280,12.82) (41160,14.712) (47040,18.052) (52822,20.229) (57624,22.085) (62720,23.937) (67914,26.118) (74088,28.379) (79380,30.415) (90552,34.626) (101920,38.911) (112112,42.761) (127008,48.555) (142296,55.411) (161700,63.049) (182182,70.848) (211680,82.303) (241472,77.964)};
\addplot[color=sf15u,mark=*,mark size=\SpeedForcePlotMarkSize,line width=\SpeedForcePlotLineWidth] coordinates {(1176,4.647) (1764,6.304) (2646,10.257) (3528,13.684) (4410,17.09) (4704,18.214) (5880,22.75) (6272,24.275) (7350,28.408) (9408,36.358) (11760,45.412) (14112,54.549) (16464,63.56) (19208,74.122) (21168,81.77)};
\addplot[color=sf20c,mark=square*,mark size=\SpeedForcePlotMarkSize,line width=\SpeedForcePlotLineWidth] coordinates {(1176,1.374) (1764,1.713) (2646,2.101) (3528,2.988) (4410,3.641) (4704,3.838) (5880,4.677) (6272,5.008) (7350,5.782) (9408,7.346) (11760,9.095) (14112,10.849) (16464,12.6) (19208,14.613) (21168,16.108) (23520,17.794) (24696,18.709) (27440,20.722) (28812,21.752) (31360,23.639) (33614,26.066) (35280,27.336) (41160,31.797) (47040,37.493) (52822,42.123) (57624,46.028) (62720,49.891) (67914,54.144) (74088,59.07) (79380,63.233) (90552,72.205) (101920,81.265) (112112,77.32)};
\addplot[color=sf20u,mark=*,mark size=\SpeedForcePlotMarkSize,line width=\SpeedForcePlotLineWidth] coordinates {(1176,10.756) (1764,16.106) (2646,21.708) (3528,32.057) (4410,40.033) (4704,42.683) (5880,53.354) (6272,56.892) (7350,66.633) (9408,83.299)};
\addplot[only marks,red,mark=x,mark size=\SpeedForceEndpointMarkSize,line width=\SpeedForceEndpointLineWidth,forget plot] coordinates {(1016064,80.17) (412776,82.131) (916300,84.259) (271656,75.655) (790272,78.937) (142296,82.968) (588000,82.299) (74088,81.292) (241472,77.964) (21168,81.77) (112112,77.32) (9408,83.299)};
\end{axis}
\end{tikzpicture}
\endgroup
\par{\small (b) Peak reserved VRAM\par}
\end{minipage}

\vspace{1em}

\begingroup
\definecolor{sf5c}{HTML}{1f77b4}
\definecolor{sf5u}{HTML}{ff7f0e}
\definecolor{sf6c}{HTML}{2ca02c}
\definecolor{sf6u}{HTML}{d62728}
\definecolor{sf8c}{HTML}{9467bd}
\definecolor{sf8u}{HTML}{8c564b}
\definecolor{sf10c}{HTML}{e377c2}
\definecolor{sf10u}{HTML}{7f7f7f}
\definecolor{sf15c}{HTML}{bcbd22}
\definecolor{sf15u}{HTML}{17becf}
\definecolor{sf20c}{HTML}{393b79}
\definecolor{sf20u}{HTML}{e6550d}

\newcommand{\cutoffLegendMark}[2]{%
  \tikz[baseline=-.5ex]{%
    \draw[#1,line width=.6pt] (0,0)--(3mm,0);
    \draw[#1,mark=#2,mark size=.9pt,line width=.6pt]
      plot coordinates {(1.5mm,0)};
  }%
}

\centering
\scriptsize
\setlength{\fboxsep}{3pt}
\setlength{\tabcolsep}{3pt}
\noindent\fbox{%
  \begin{tabular}{@{}l*{6}{c}@{}}
    Cutoff (\AA) & 5 & 6 & 8 & 10 & 15 & 20 \\
    Checkpointed
      & \cutoffLegendMark{sf5c}{square*}
      & \cutoffLegendMark{sf6c}{square*}
      & \cutoffLegendMark{sf8c}{square*}
      & \cutoffLegendMark{sf10c}{square*}
      & \cutoffLegendMark{sf15c}{square*}
      & \cutoffLegendMark{sf20c}{square*} \\
    Uncheckpointed
      & \cutoffLegendMark{sf5u}{*}
      & \cutoffLegendMark{sf6u}{*}
      & \cutoffLegendMark{sf8u}{*}
      & \cutoffLegendMark{sf10u}{*}
      & \cutoffLegendMark{sf15u}{*}
      & \cutoffLegendMark{sf20u}{*}
  \end{tabular}%
  \hspace{7pt}%
  \textcolor{red}{$\times$}\enspace Last successful size%
}\par
\endgroup

\par
\caption{SpeedForce energy-and-force inference on BPHopt zeolite using cached graphs on an NVIDIA H100 with paired versions either using activation checkpointing or no activation checkpointing.}
\label{fig:speedforce-cutoff-scaling}
\end{figure*}

Activation checkpointing is a general memory-saving technique that can be applied across NNIP architectures \cite{chen2016training}. During inference with an NNIP that computes forces as energy gradients, checkpointing reduces the memory needed to retain forward activations by recomputing selected activations during differentiation. In SpeedForce, we apply it to computing distance-based features and the initial messages between neighboring atoms. We measure the effect on memory use and inference latency using periodically replicated zeolite systems at cutoff radii from 5 to 20~\AA{}. At each cutoff, we use the same model weights with and without checkpointing.

At the 5~\AA{} cutoff used in the main benchmark, activation checkpointing increases the largest successfully evaluated system from 412,776 to 1,016,064 atoms ($2.46\times$). On the 412,776-atom system, checkpointing reduces peak reserved GPU memory by a factor of 2.26 while increasing mean energy-and-force inference latency from 402 to 485~ms ($1.21\times$). The gain in system size grows with the cutoff radius as each atom interacts with more neighbors. At 20~\AA{}, checkpointing increases the largest successfully evaluated system from 9,408 to 112,112 atoms ($11.9\times$). On the 9,408-atom system, it reduces peak reserved GPU memory by a factor of 11.34 while increasing mean inference latency from 412 to 519~ms ($1.26\times$).


\end{document}